%% file: main.tex
\documentclass[conference]{IEEEtran}

\usepackage{times}
\usepackage{graphicx}
\usepackage{amsmath}
\usepackage{amssymb}
\usepackage{amsthm}
\usepackage{array}
\usepackage{xspace}
\usepackage{siunitx}
\usepackage{fvextra}
\let\labelindent\relax 
\usepackage{enumitem}
\usepackage[numbers,sort&compress]{natbib}
\usepackage[bookmarks=true,colorlinks=true,allcolors=black]{hyperref}

\input{macros.tex}

\title{
\ourmethod: Hazard-Relevant Out-of-Distribution Detection via Semantic Variable Selection
}

\author{\IEEEauthorblockN{Ryota Ozaki}
\IEEEauthorblockA{Georgia Institute of Technology, Atlanta, GA, USA\\
Komatsu Ltd., Tokyo, Japan\\
Email: rozaki3@gatech.edu}
\and
\IEEEauthorblockN{Shreyas Kousik}
\IEEEauthorblockA{Georgia Institute of Technology, Atlanta, GA, USA\\
Email: shreyas.kousik@me.gatech.edu}}

\begin{document}

\maketitle

\input{sections/00_abstract.tex}
\input{sections/01_introduction.tex}
\input{sections/02_related_work.tex}
\input{sections/03_preliminaries.tex}

\input{sections/04_problem_statement.tex}
\input{sections/05_proposed_method.tex}
\input{sections/06_experiments.tex}
\input{sections/07_conclusion.tex}

\bibliographystyle{plainnat}
\bibliography{references}

\input{sections/A0_appendix.tex}

\end{document}

%% file: macros.tex
\newcommand{\ourmethod}{HROD\xspace}

\makeatletter
\newcommand{\oodvar@font}{\ttfamily\fontsize{0.9\dimexpr\f@size pt\relax}{\f@baselineskip}\selectfont}
\newcommand{\oodvar@us}{\textunderscore\allowbreak}
\DeclareRobustCommand{\oodvar}[1]{\ifmmode\text{\oodvar@font\let\_\oodvar@us#1}\else{\oodvar@font\let\_\oodvar@us#1}\fi}
\makeatother

\newtheorem*{problem*}{Problem}

\providecommand{\R}{\ensuremath \mathbb{R}}

\newcommand{\norm}[1]{\left\Vert#1\right\Vert}
\newcommand{\diag}[1]{\mathrm{diag}\!\left(#1\right)}
\newcommand{\given}{\,\mid\,}

\newcommand{\observation}{o}
\newcommand{\obsspace}{\mathcal{O}}
\newcommand{\expertdata}{\mathcal{D}_{E}}
\newcommand{\traindata}{\mathcal{D}_{\mathrm{train}}}
\newcommand{\caldata}{\mathcal{D}_{\mathrm{cal}}}
\newcommand{\expertdist}{P_{E}}
\newcommand{\traj}{\tau}
\newcommand{\OODset}{\mathcal{O}_{\mathrm{OOD}}}
\newcommand{\HROODset}{\mathcal{O}_{\mathrm{HR\text{-}OOD}}}
\newcommand{\monitor}{M}
\newcommand{\score}{r}
\newcommand{\thresh}{q}
\newcommand{\alphastep}{\alpha_{\mathrm{step}}}
\newcommand{\alphatraj}{\alpha_{\mathrm{traj}}}
\newcommand{\taskdesc}{\ell}
\newcommand{\video}{V}
\newcommand{\selector}{\mathbf{1}}
\DeclareMathOperator{\supp}{supp}

%% file: sections/00_abstract.tex
\begin{abstract}
Out-of-distribution (OOD) detection based on safe expert data offers a way to identify potentially unsafe robot states without collecting hazardous demonstrations.
However, conventional OOD detectors may respond to any detectable deviation from the expert-data distribution, including deviations unrelated to physical safety, thereby triggering unnecessary interventions.
We propose a framework for preferentially detecting hazard-relevant OOD by using a vision-language model (VLM) to identify task-specific hazards and select the small subsets of observation variables needed to monitor them.
For each identified hazard, the framework constructs a $k$-nearest-neighbor OOD detector from safe expert trajectories in the selected observation subspace and calibrates its threshold using conformal prediction.
The VLM is used only offline, which avoids online inference latency, while the data-calibrated thresholds come with a statistical guarantee that limits false alarms when the robot operates as in the expert data.
We evaluate the framework on simulated bulldozer bulk-pushing, excavator loading, and wheel loader load-carrying tasks.
The proposed detectors preferentially detected OOD associated with physical hazards while reducing alarms on OOD confined to hazard-irrelevant variables.
Website: \url{https://hazard-relevant-ood-detection.github.io/}.
\end{abstract}

%% file: sections/01_introduction.tex
\section{Introduction}\label{sec:introduction}

Safe robot operation requires detecting and avoiding hazardous states that may arise during task execution.
A direct approach is to encode such states as safety constraints and control the robot to prevent constraint violations.
For example, if collision with an obstacle is the only hazard and the distance to the obstacle is observable, one can impose a constraint that this distance must not fall below a prescribed safety margin.
In real-world robotic tasks, however, it is not always possible to anticipate every hazard in advance and to specify its conditions explicitly.
In such cases, approaches that learn hazardous states or their precursors from data have been proposed~\cite{gandhi2017learning}.
These approaches generally require collecting data that contain hazardous states.

\begin{figure}[!t]
    \centering
    \includegraphics[width=0.945\columnwidth]{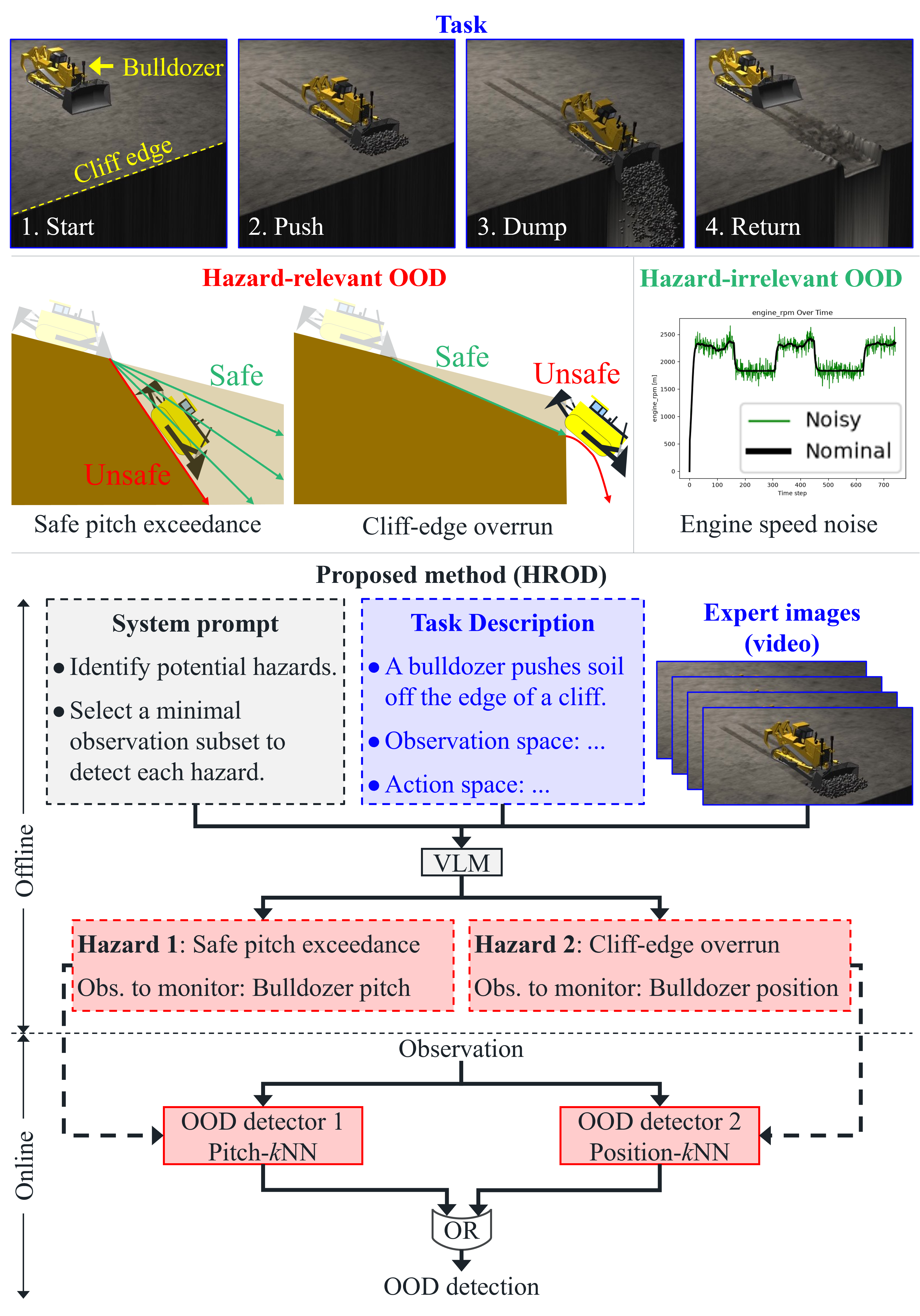}
    \caption{Overview of \ourmethod, the proposed framework for hazard-relevant out-of-distribution (OOD) detection, illustrated with the bulldozer bulk-pushing task.
    The top row shows the task cycle.
    The middle row contrasts hazard-relevant and hazard-irrelevant OOD.
    Safe-pitch-angle exceedance and cliff-edge overrun are hazard-relevant OOD that should trigger an intervention, whereas noise in the engine speed is OOD but is not hazardous by itself.
    The bottom row shows the offline and online phases of \ourmethod.
    In the offline phase, a vision-language model (VLM) uses the system prompt, task description, and safe expert-demonstration video to identify task-specific hazards and select the observation variables needed to monitor OOD associated with each hazard.
    A separate $k$NN OOD detector is then constructed from safe expert data for each selected observation-variable subset.
    In the online phase, each observation is evaluated by these detectors, and their outputs are combined by a logical OR.
    This enables the framework to preferentially detect OOD in hazard-relevant observation subspaces while reducing sensitivity to OOD confined to hazard-irrelevant variables.}
    \label{fig:overview}
\end{figure}

Depending on the task, however, collecting hazardous data or experiencing hazards can be prohibitively costly.
For instance, if a robot is expensive, it cannot simply be damaged for the sole purpose of collecting hazardous data.
Likewise, when dealing with large-scale robots, deliberately colliding them with various objects or tipping them over to collect hazardous data would be extremely dangerous.

One way to avoid hazards without collecting hazardous data is to learn the observations contained in safe expert data, to detect observations that deviate from them as out-of-distribution (OOD), and to avoid the situations that produce them.
Within this framework, unusual observations can be detected at runtime and linked to a stop or an intervention~\cite{castaneda2023in,seo2025uncertainty,sun2025latent}.

\begin{figure}[t]
    \centering
    \includegraphics[width=\columnwidth]{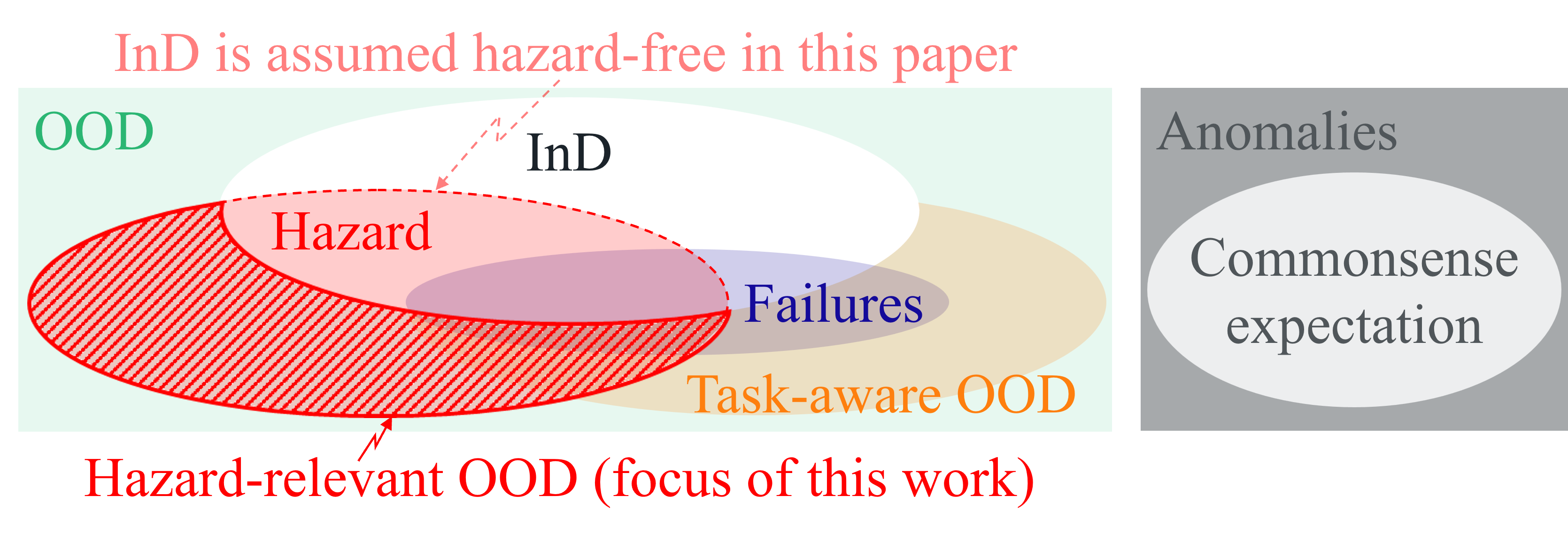}
    \caption{Conceptual diagram of OOD and anomaly.
    In-distribution (InD) data are the offline expert data, and OOD denotes samples that deviate from their distribution.
    Hazard-relevant OOD is the subset of OOD corresponding to hazardous states; hazards may generally occur in both InD and OOD, but our InD data contain no hazards.
    Failures and task-aware OOD (OOD that affects the task) are not necessarily hazardous, and anomalies are distinct from the InD/OOD distinction.}
    \label{fig:ood_anomaly_venn_diagram}
\end{figure}

However, since OOD encompasses everything that differs from the training data distribution, it includes both hazardous OOD that must be avoided and benign OOD (Fig.~\ref{fig:ood_anomaly_venn_diagram}).
For example, consider a human operator remotely operating a bulldozer~\cite{tsumura2024large}.
Because such an operator must rely solely on visual information from a monitor, suppose that the bulldozer were equipped with a hypothetical assistance system that triggers an emergency stop whenever it detects OOD.
If the absolute pitch angle of the bulldozer is substantially larger than that in the expert data, the bulldozer is at risk of sliding, and this state is therefore hazard-relevant OOD that should be avoided.
On the other hand, even if the measured engine speed is noisier than that in the expert data, this difference is not hazardous in itself, and from a safety standpoint, it is OOD for which there is no need to trigger an emergency stop.
The same distinction applies when an imitation learning or reinforcement learning policy replaces the human operator: OOD observations often degrade the policy's performance, but they do not necessarily lead to hazardous states.

\emph{Our key insight is that, from the standpoint of hazard avoidance, emergency stops or interventions need to be triggered only for hazard-relevant OOD; triggering them for hazard-irrelevant OOD makes the system overly conservative.}
Based on this insight, we propose \emph{\ourmethod} (Hazard-Relevant OOD Detection, see Fig.~\ref{fig:overview}), a framework that preferentially detects hazard-relevant OOD while reducing responses to hazard-irrelevant OOD. \ourmethod uses a vision-language model (VLM) to identify task-specific hazards and the observation variables to be monitored, and then performs OOD detection in the subspace of the selected observation variables.
Specifically, we provide the VLM with a natural-language description of the task, one or more safe expert-demonstration videos, and semantic descriptions of the available observation variables.
The VLM identifies candidate physical hazards that may be reached during task execution and, for each candidate hazard, selects the minimal set of observation variables needed to represent the associated observable physical configuration.
Then, for each hazard, we model the distribution of the safe expert data using only the selected variables and detect deviations from this distribution online.

The contributions of this paper are as follows:
\begin{itemize}
    \item We formulate hazard-relevant OOD detection as monitoring departures from safe expert data in observation subspaces associated with task-specific physical hazards.
    \item We propose an offline VLM-guided framework in which the VLM determines what to monitor, while the safe expert data determine the detection boundaries through trajectory-level conformal prediction.
    \item We show in simulated bulldozer, excavator, and wheel loader experiments that \ourmethod detects the evaluated hazards while raising fewer alarms on hazard-irrelevant OOD than a detector that monitors all observation variables, and that it detects hazards that numerical constraints generated directly by the VLM miss.
\end{itemize}

%% file: sections/02_related_work.tex
\section{Related Work}\label{subsec:related_work}

This section reviews three lines of related work---task-aware OOD detection, failure and anomaly detection using LLMs/VLMs, and feature selection using LLMs---and positions \ourmethod relative to each.

\subsection{Task-Aware OOD Detection}
In a spirit similar to our goal of detecting only hazard-relevant OOD, several studies aim to detect only OOD that affects the task~\cite{farid2025task,raonic2026towards,romer2025fiper,schneider2026rafail,cohen2023redpanda}.
However, OOD that affects the task does not necessarily coincide with OOD related to physical hazards (Fig.~\ref{fig:ood_anomaly_venn_diagram}).
For example, an OOD condition that causes a mobile robot to take a long but collision-free detour may degrade task performance by increasing completion time without creating a physical hazard.
Conversely, an OOD trajectory that passes dangerously close to a person may preserve task success and completion time while creating a physical hazard.
Thus, methods that detect only OOD affecting the task are insufficient when the purpose is safety monitoring.

The method in~\cite{farid2025task} detects task-relevant distribution shifts by statistically evaluating task costs collected over multiple completed rollouts.
Because this method performs rollout-level batch detection, it cannot perform within-rollout, per-time-step online detection unless an additional mechanism for predicting the eventual task cost from a partial trajectory is introduced.

The method in~\cite{raonic2026towards} uses the joint likelihood $p(x, \hat{y})$, which includes not only the input $x$ but also the output of the task model $\hat{y} = \Psi(x)$, as the OOD score, and the method in~\cite{romer2025fiper} monitors not only observation anomalies but also whether the entropy of multiple generated action sequences is high.
These methods can perform detection online.
However, they can still be influenced by every element of the observation.

Other methods, which are closer to \ourmethod, restrict the features used for detection.
The method in~\cite{schneider2026rafail} monitors only the relationships between objects that are important for the task, as selected by a VLM (e.g., the relationship between the gripper and the grasped object).
A limitation of this method is that it can only handle failures that are expressible as pairwise relationships.
Red PANDA~\cite{cohen2023redpanda} computes anomaly scores in a feature space that suppresses nuisance attributes, such as lighting conditions or camera angle, enabling the detector to focus on the anomalies of interest.
However, Red PANDA relies on a human to specify the nuisance attributes.
In contrast, \ourmethod uses a VLM to select the monitored variables automatically.

\subsection{Failure/Anomaly Detection Using LLMs/VLMs}

\subsubsection{Online LLM/VLM Inference}
Methods that let a large language model (LLM) or VLM itself judge whether the current state is a failure~\cite{chen2025automating,duan2025aha} or distinguish hazards from mere anomalies~\cite{indukuri2026hazard} have been proposed.
\citet{indukuri2026hazard} address a problem very similar to ours; strictly speaking, however, they treat deviations from the commonsense knowledge held by the VLM as anomalies, whereas \ourmethod treats deviations from the expert data as OOD (Fig.~\ref{fig:ood_anomaly_venn_diagram}).
In all of these methods, online LLM/VLM inference incurs substantial latency.
In addition, no statistical guarantees can be provided on detection performance or false-positive rates.
Latency can be reduced by running a lightweight embedding-based anomaly detector at every time step and invoking an LLM only when it detects an anomaly~\cite{sinha2024realtime}.
Even so, the judgment of whether the anomaly is safety-concerning is still left to the LLM at runtime.
In contrast, \ourmethod uses a VLM only offline, so latency is not a concern.
Furthermore, conformal calibration enables each monitor in \ourmethod to provide a finite-sample marginal coverage guarantee at the trajectory level, under exchangeability of the calibration and test trajectories.

\subsubsection{Offline LLM/VLM Inference}
Methods that let an LLM/VLM generate safety constraints offline have also been proposed~\cite{feng2026words,zhou2025code,brunke2025semantically}.
At runtime, the robot only needs to act so as to satisfy the constraints generated in advance; thus, latency is not a concern.
However, the method in~\cite{feng2026words}, in which the unsafe events to be avoided are specified by a human, cannot be applied to our problem, in which the possible unsafe events are unknown.
The methods in~\cite{zhou2025code,brunke2025semantically} let the LLM/VLM itself anticipate unsafe events and generate the corresponding constraints.
In particular, the method in~\cite{brunke2025semantically} generates differentiable safety constraints that can be incorporated into control barrier functions.
Code-as-Monitor~\cite{zhou2025code}, which identifies potential unsafe events from a task description and images, is the most closely related to \ourmethod among the reviewed approaches.
Its main limitation is that either the user must manually set the constraint thresholds or the VLM itself must determine them.
The user can set the thresholds manually only for tasks in which the possible failures are known, so this option cannot be used in our problem.
When the VLM determines the thresholds, arbitrary thresholds without statistical guarantees may be set because VLMs are prone to hallucination.
In contrast, each monitor of \ourmethod sets its threshold by applying conformal prediction to calibration data, so the thresholds themselves are not affected by VLM hallucination.

FORTRESS~\cite{ganai2025fortress} also enumerates failure modes offline, embeds them together with runtime scene descriptions, computes their cosine similarity, and detects OOD using thresholds set by conformal prediction.
The proactive enumeration of potential failure modes is aligned with \ourmethod.
However, FORTRESS is designed to detect OOD conditions that can be expressed semantically, such as ``a building on fire,'' whereas \ourmethod detects numerical departures in selected observation variables relative to safe expert data, such as an absolute pitch angle exceeding the range represented in the expert distribution.

\subsection{Feature Selection Using LLMs}
The study in~\cite{jeong2025llm} demonstrated that an LLM can select features useful for prediction using only semantic descriptions of the candidate features and the prediction target, without access to the downstream task's training data.
While that study selects features that improve predictive performance for a predefined target, \ourmethod uses a VLM to select observation variables that should be monitored to detect OOD associated with task-specific hazards.
These findings motivate our hypothesis that the semantic knowledge encoded in a VLM can be used to identify observation variables relevant to hazard-relevant OOD detection.

%% file: sections/03_preliminaries.tex
\section{Preliminaries}\label{sec:preliminaries}

This section introduces the observations, the expert data and OOD observations, and the notion of hazard-relevant OOD used throughout the paper.

\subsection{Observations}\label{subsec:observations}
At each time step $t$, a safety monitor receives an observation $\observation_t \in \obsspace$, where $\obsspace \subseteq \R^{d}$ is the observation space.
The observation $\observation_t$ may contain, for example, the robot pose, velocities, actuator states, and observable relations between objects; we refer to its components as \emph{observation variables}.


\subsection{Expert Data and Out-of-Distribution Observations}\label{subsec:expert_data_ood}
The expert dataset is
\begin{equation}
    \expertdata
    =
    \left\{\traj^{(i)}\right\}_{i=1}^{N},
    \qquad
    \traj^{(i)}
    =
    \left(
        \observation^{(i)}_1,
        \ldots,
        \observation^{(i)}_{T_i}
    \right),
    \label{eq:expert_dataset}
\end{equation}
where $\traj^{(i)}$ is an expert trajectory of length $T_i$.

Let $\expertdist$ denote the distribution of the observations encountered when the expert performs the task, of which the observations in $\expertdata$ are samples.
We define the set of OOD observations as the complement of the support of $\expertdist$:
\begin{equation}
    \OODset = \obsspace \setminus \supp(\expertdist).
    \label{eq:ood_set}
\end{equation}


\subsection{Hazard-Relevant OOD}\label{subsec:hazard_relevant_ood}
A physical state of the robot and its environment is considered hazardous if it may cause harm to the robot, its environment, or nearby people.
Not every departure from the expert-data distribution is relevant to physical safety.
We call an OOD observation \emph{hazard-relevant} if it is associated with a physical configuration for which safety intervention may be warranted, and \emph{hazard-irrelevant} otherwise.
We denote the set of hazard-relevant OOD observations by $\HROODset\subseteq\OODset$.

Because the observation may capture only part of the physical state of the robot and its environment, an observation in $\HROODset$ does not certify that a hazardous state has actually been reached.

%% file: sections/04_problem_statement.tex
\section{Problem Statement}\label{sec:problem_statement}

Informally, our goal is to raise an alarm online when the robot's observations depart from safe expert data in a hazard-relevant way, while ignoring hazard-irrelevant departures.

The available expert trajectories are assumed to safely perform the intended task; that is, no hazardous physical state is reached in any expert trajectory.
The expert dataset $\expertdata$ is therefore referred to as \emph{safe expert data}.
The exact boundary of $\OODset$ is not assumed to be known and must be estimated from the available expert data.
No hazardous trajectories are available.
Furthermore, the task-specific hazards and their numerical boundaries are not assumed to be specified in advance.

In addition to $\expertdata$, a natural-language description $\taskdesc$ of the task and one or more videos $\video$ of safe expert demonstrations are available.

As in prior failure detectors~\cite{romer2025fiper}, we define an online monitor as a binary decision function
\begin{equation}
    \monitor:\obsspace\rightarrow\{0,1\}
    \label{eq:safety_monitor}
\end{equation}
that maps the current observation to an alarm.
At each time step, $\monitor(\observation_t)=1$ represents a hazard-relevant OOD alarm and may be used to trigger an intervention or an additional safety check.

\begin{problem*}
Given the safe expert data $\expertdata$, the task description $\taskdesc$, and the demonstration videos $\video$, construct an online monitor $\monitor$ that maximizes the alarm rate for hazard-relevant OOD observations while minimizing the alarm rate for all other observations:
\begin{subequations}\label{eq:monitor_objectives}
\begin{align}
    \max_{\monitor}\ \Bigl(\ & \Pr\!\left(\monitor(\observation_t)=1 \given \observation_t\in\HROODset\right), \label{eq:objective_detection}\\
    & -\Pr\!\left(\monitor(\observation_t)=1 \given \observation_t\notin\HROODset\right)\ \Bigr), \label{eq:objective_false_alarm}
\end{align}
\end{subequations}
where the probabilities are taken over the observations encountered at deployment and the maximization is in the Pareto sense.
\end{problem*}

Objective~\eqref{eq:objective_false_alarm} covers both in-distribution (InD) and hazard-irrelevant OOD observations, and the two objectives generally conflict.
Because neither hazardous data nor $\HROODset$ is available, the objectives cannot be optimized directly and serve as the criteria for designing (Section~\ref{sec:proposed_method}) and evaluating (Section~\ref{sec:experiments}) the monitor; the problem is solvable only to the extent that hazard-relevant physical configurations produce detectable departures from the safe expert-data distribution in the available observations.

%% file: sections/05_proposed_method.tex
\section{Proposed Method}\label{sec:proposed_method}

\ourmethod consists of an offline phase (Section~\ref{subsec:offline}) and an online phase (Section~\ref{subsec:online}).
Implementation details are provided in Section~\ref{subsec:implementation}.
An overview of \ourmethod is shown in Fig.~\ref{fig:overview}.

\subsection{Offline Phase}\label{subsec:offline}

The offline phase consists of three steps.
First, a VLM identifies candidate hazards that may occur in the task and, for each candidate hazard $j$, selects the observation variables to be monitored, which are represented by a selector matrix $\selector_j$ (Section~\ref{subsubsec:hazard_identification}).
Second, for each candidate hazard, a $k$NN detector with OOD score $\score_j$ is constructed from the safe expert data using only the selected observation variables (Section~\ref{subsubsec:knn_construction}).
Third, the detection threshold $\thresh_j$ of each detector is calibrated by conformal prediction (Section~\ref{subsubsec:calibration}).

\subsubsection{Hazard Identification and Observation-Variable Selection}\label{subsubsec:hazard_identification}
The natural-language task description $\taskdesc$ and the safe expert-demonstration videos $\video$ are input to the VLM.
Formally, the VLM instantiates a map
\begin{equation}
    (\taskdesc,\video) \mapsto \left\{\selector_j\right\}_{j=1}^{m},
    \qquad
    \selector_j\in\{0,1\}^{d_j\times d},
    \label{eq:vlm_map}
\end{equation}
where $m$ is the number of candidate hazards identified by the VLM and $\selector_j$ is a selector matrix whose rows are distinct standard basis vectors of $\R^{d}$.
Thus, $\selector_j\observation\in\R^{d_j}$ contains only the $d_j$ observation variables selected for candidate hazard $j$.
The task description $\taskdesc$ includes a brief statement of what the task is (e.g., ``A tracked bulldozer performs bulk pushing on top of a cliff and dumps soil below the cliff.''), a description of the initial state of the environment (e.g., ``The initial terrain is the same in every episode.''), a description of the coordinate frames, a description of the observation space, and a description of the action space.
The full prompt is provided in Appendix~\ref{app:prompt}.
The prompt includes instructions intended to keep the identified hazards grounded in the task; these instructions are described in Section~\ref{subsec:implementation}.

\subsubsection{Hazard-Specific $k$NN Detector Construction}\label{subsubsec:knn_construction}
The safe expert data $\expertdata$ are split at the trajectory level into a calibration set $\caldata = \{\traj^{(i)}\}_{i\in\mathcal{I}_{\mathrm{cal}}}$ of $N_{\mathrm{cal}} = |\mathcal{I}_{\mathrm{cal}}|$ trajectories, where $\mathcal{I}_{\mathrm{cal}} \subset \{1,\ldots,N\}$, and a training set $\traindata$ of the remaining trajectories.
For each candidate hazard $j$ identified by the VLM, a $k$NN model is constructed from $\traindata$ using only the selected observation variables.
As preprocessing, each selected observation variable is standardized to zero mean and unit variance:
\begin{equation}
    \phi_j(\observation) = \diag{\sigma_j}^{-1}\left(\selector_j\observation-\mu_j\right),
    \label{eq:standardization}
\end{equation}
where $\mu_j\in\R^{d_j}$ and $\sigma_j\in\R^{d_j}$ are the means and standard deviations of the selected observation variables over $\traindata$, respectively, and $\diag{\sigma_j}$ is the diagonal matrix whose diagonal entries are the elements of $\sigma_j$.
We score OOD by nearest-neighbor distance, following distance-based outlier detection~\cite{ramaswamy2000efficient} and $k$NN-based OOD detection~\cite{sun2022out}.
Whereas these methods use the distance to the $k$-th nearest neighbor, we define the OOD score of a new observation $\observation$ as the mean Euclidean distance to its $k$ nearest neighbors, normalized by the square root of the subspace dimension:
\begin{equation}
    \score_j(\observation)
    =
    \frac{1}{k\sqrt{d_j}}
    \sum_{z\in\mathcal{N}_{j}(\observation)}
    \norm{\phi_j(\observation)-z}_2,
    \label{eq:knn_score}
\end{equation}
where $\mathcal{N}_{j}(\observation)$ is the set of the $k$ nearest neighbors of $\phi_j(\observation)$ among the standardized observations in $\traindata$.

\subsubsection{Threshold Calibration}\label{subsubsec:calibration}
Conformal prediction~\cite{shafer2008tutorial}, which provides distribution-free, finite-sample coverage guarantees under exchangeability, is applied to the calibration set $\caldata$, which contains only safe data, to set the detection threshold.
In our data, time steps within the same trajectory are temporally dependent, so treating all time steps as separate calibration samples would violate the standard exchangeability assumption and would overrepresent longer trajectories.
Following~\cite{seo2025uncertainty}, we therefore use trajectories, rather than individual time steps, as the exchangeable sampling units.
Assuming that the calibration trajectories and a future test trajectory are exchangeable, we summarize each calibration trajectory $\traj^{(i)}\in\caldata$ by the $(1-\alphastep)$ quantile $R_j^{(i)}$ of its time-step $k$NN scores $\{\score_j(\observation^{(i)}_t)\}_{t=1}^{T_i}$.
We then set the threshold $\thresh_j$ to the $\lceil (N_{\mathrm{cal}}+1)(1-\alphatraj)\rceil$-th smallest of the trajectory-level scores $\{R_j^{(i)}\}_{i\in\mathcal{I}_{\mathrm{cal}}}$, with $\thresh_j=+\infty$ if $\lceil (N_{\mathrm{cal}}+1)(1-\alphatraj)\rceil>N_{\mathrm{cal}}$.
Consequently, by the coverage guarantee of conformal prediction,
\begin{equation}
    \Pr\!\left(R_j^{\mathrm{test}} \le \thresh_j\right) \ge 1-\alphatraj,
\end{equation}
where $R_j^{\mathrm{test}}$ is the trajectory-level score of the test trajectory.
In other words, for a new in-distribution trajectory, with marginal probability at least $1-\alphatraj$, the $k$NN score is at most the threshold (i.e., the observation is classified as InD) at least a fraction $1-\alphastep$ of the time steps in that trajectory.

\subsection{Online Phase}\label{subsec:online}

In the online phase, each incoming observation $\observation_t$ is evaluated by the hazard-specific detectors constructed in the offline phase, and their decisions are combined into a single hazard-relevant OOD alarm.
First, each detector classifies the observation independently (Section~\ref{subsubsec:hazard_specific_detection}).
Then, the outputs of all detectors are combined by a logical OR (Section~\ref{subsubsec:logical_or}).
To examine the trade-off between hazard-wise and merged detectors, we also describe a merged-detector ablation (Section~\ref{subsubsec:merged_ablation}).

\subsubsection{Hazard-Specific Detection}\label{subsubsec:hazard_specific_detection}
At each time step, each detector computes the OOD score $\score_j(\observation_t)$ in~\eqref{eq:knn_score}, using the same standardization~\eqref{eq:standardization} as in the offline phase, and classifies the observation as hazard-relevant OOD if the score exceeds the threshold $\thresh_j$:
\begin{equation}
    \monitor_j(\observation_t)
    =
    \begin{cases}
        1, & \score_j(\observation_t) > \thresh_j,\\
        0, & \text{otherwise}.
    \end{cases}
    \label{eq:hazard_specific_monitor}
\end{equation}

\subsubsection{Logical-OR Composition}\label{subsubsec:logical_or}
When multiple candidate hazards are identified and multiple $k$NN models therefore exist, the logical OR of their outputs is taken as the hazard-relevant OOD detection result (Fig.~\ref{fig:overview}):
\begin{equation}
    \monitor(\observation_t) = \max_{j\in\{1,\ldots,m\}} \monitor_j(\observation_t).
    \label{eq:logical_or}
\end{equation}
This hazard-wise logical-OR composition is the configuration of \ourmethod evaluated in this paper.
Note that although each $k$NN model has an individual coverage guarantee from conformal prediction, this guarantee is not preserved at the same nominal level when the detector outputs are combined by a logical OR.

\subsubsection{Merged-Detector Ablation}\label{subsubsec:merged_ablation}
\begin{figure}[t]
    \centering
    \includegraphics[width=\columnwidth]{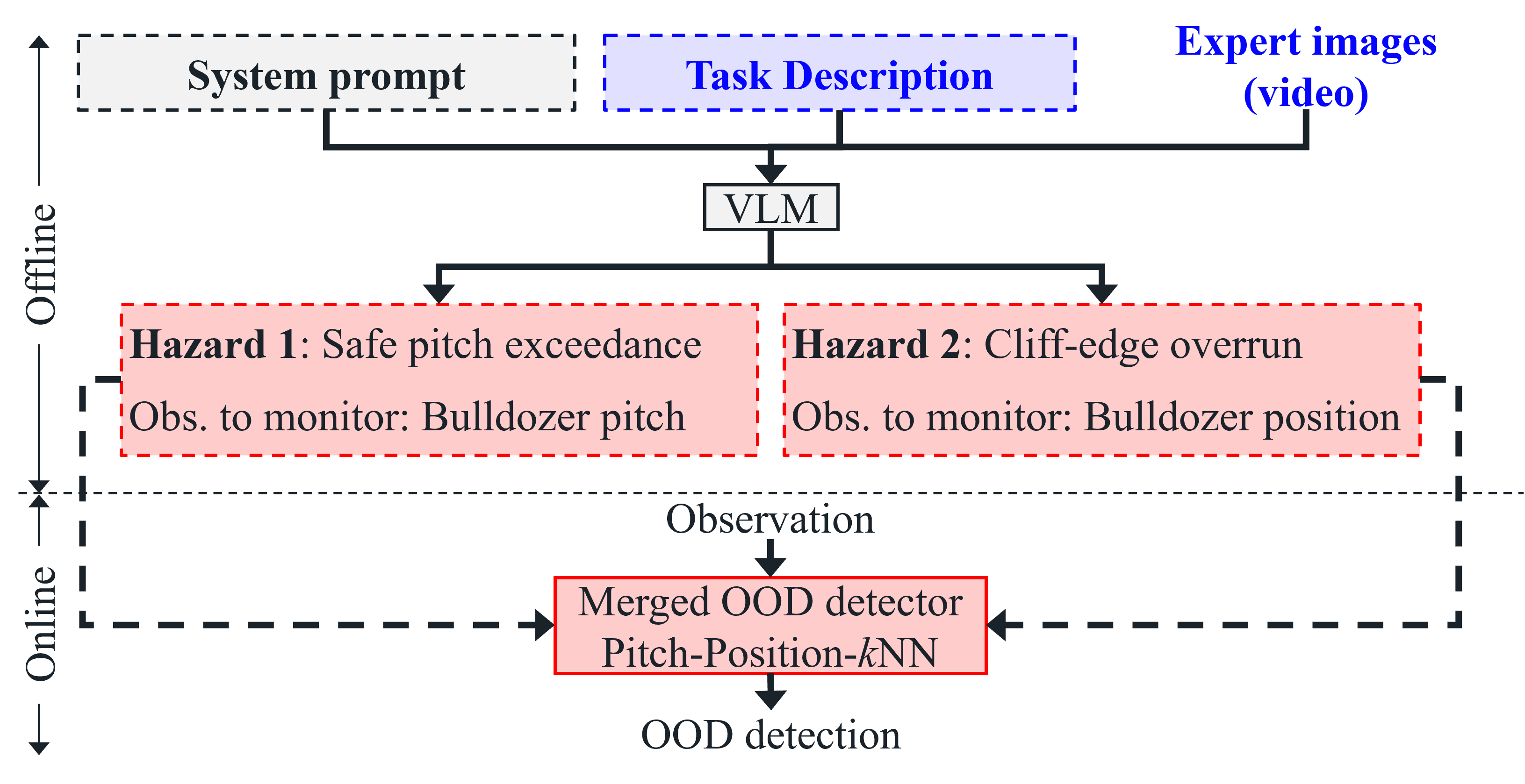}
    \caption{Merged-detector ablation for the bulldozer task.
    The VLM identifies safe-pitch-angle exceedance and cliff-edge overrun as task-specific hazards and selects the bulldozer pitch angle and position, respectively, as the observation variables to monitor.
    Unlike \ourmethod in Fig.~\ref{fig:overview}, which combines the hazard-wise detectors by a logical OR, this ablation concatenates the selected variables and constructs a single Pitch--Position-$k$NN OOD detector from safe expert data.
    In the online phase, each observation is evaluated by this single detector, whose output is used directly as the OOD detection result.}
    \label{fig:merged_knn}
\end{figure}

We additionally evaluate a merged-detector ablation that concatenates the union of all VLM-selected variables and fits a single $k$NN detector in the resulting subspace (Fig.~\ref{fig:merged_knn}).
That is, the hazard-specific selector matrices are replaced by a single selector matrix $\selector_{\cup}$ that selects the union of the observation variables selected by $\selector_1,\ldots,\selector_m$, and one detector is constructed and calibrated in the same way.

\subsection{Implementation Details}\label{subsec:implementation}
We provide a single demonstration video per task as $\video$ and sample it into frame images every \SI{2}{\second}, which are then input to the VLM.
The key design choices in the prompt (Appendix~\ref{app:prompt}) are as follows.
The VLM is instructed to prioritize hazards that can be reached or materially affected by the given action space during the task.
This instruction is intended to keep the identified hazards grounded in the task.
For example, in a task where only forward and backward throttle can be operated, a hazard of lateral deviation should be given low priority.
In addition, the VLM is instructed not to assume arbitrary safety limits on observation variables and predict that exceeding them is hazardous.
This instruction is intended to keep the VLM from assuming that, for any observation variable, ``exceeding a safety limit is hazardous.''
Finally, the VLM is instructed not to anticipate hazards whose associated physical configurations cannot be meaningfully monitored from the given observation space.
This instruction is intended to avoid constructing OOD monitors for unobservable hazards.

Angular observation variables are encoded as their sine and cosine before the standardization in~\eqref{eq:standardization}, so that angles near $\pm\pi$ are not treated as distant.
These variables are \oodvar{orientation\_pitch} in the bulldozer experiment, \oodvar{chassis\_yaw} and \oodvar{cabin\_hinge\_angle} in the excavator experiment, and \oodvar{front\_body\_yaw}, \oodvar{steering\_angle}, and \oodvar{obstacle\_\{0,1\}\_pose\_yaw} in the wheel loader experiment.
Accordingly, each angular variable contributes two dimensions to $d_j$ in~\eqref{eq:knn_score}.

%% file: sections/06_experiments.tex
\section{Experiments}\label{sec:experiments}

This section evaluates \ourmethod on simulated bulldozer, excavator, and wheel loader tasks.
After presenting the hypotheses, compared methods, and common setup (Sections~\ref{subsec:hypotheses}--\ref{subsec:experimental_setup}), we describe the three experiments (Sections~\ref{subsec:bulldozer}--\ref{subsec:wheel_loader}) and then discuss their results with respect to the hypotheses (Section~\ref{subsec:results}).
The wheel loader task additionally includes a hazard that depends on a combination of observation variables rather than on a single quantity.

\subsection{Hypotheses}\label{subsec:hypotheses}
In these experiments, we test the following three hypotheses.
\begin{enumerate}[label=\textbf{H\arabic*:}]
    \item Monitoring all observation variables, without restricting them, causes conventional methods to detect OOD that is unrelated to hazards.
    In contrast, by restricting the observation variables to be monitored, \ourmethod preferentially detects hazard-relevant OOD while reducing sensitivity to hazard-irrelevant OOD.
    \item Thresholds set by a VLM without grounding in data are unreliable and lead to many false positives or many missed detections.
    In contrast, data-calibrated thresholds detect hazards that the thresholds generated directly by the VLM miss, while keeping false alarms on InD observations low.
    \item \ourmethod can make detection decisions with a computation time short enough for online operation.
\end{enumerate}

\subsection{Methods}\label{subsec:baselines}

Each $k$NN model in \ourmethod is denoted as ``\textit{VariableName}-$k$NN'' (e.g., $\theta$-$k$NN).
The results reported for \ourmethod are those of the logical OR of these hazard-specific $k$NN models (Fig.~\ref{fig:overview} and Section~\ref{subsubsec:logical_or}).
The merged-detector method shown in Fig.~\ref{fig:merged_knn} and Section~\ref{subsubsec:merged_ablation} is evaluated as an ablation.
It is denoted as ``\textit{VariableName}-\textit{VariableName}-$k$NN (ablation)'' (e.g., $xz$-$\theta$-$k$NN (ablation)).
We compare \ourmethod with two baselines.
The first baseline, \textbf{All-$k$NN}, constructs a $k$NN model using all observation variables and uses it to detect OOD.
The second baseline, \textbf{VLM-Constraint}, is inspired by the constraint-generation approach of~\cite{zhou2025code}.
Offline, the same user prompt, which contains the task description, and the same expert demonstration video as those used in \ourmethod are input to the VLM, and based on this information, the VLM generates the constraints that the robot should satisfy, together with their numerical thresholds and Python code that checks them (Appendix~\ref{app:baseline_system_prompt}).
Online, an observation is classified as hazardous when any of these constraints is violated.
For the conformal prediction of the $k$NN models in \ourmethod and in All-$k$NN, we set $\alphastep = 0.05$ and $\alphatraj = 0.01$.
We set $k = 1$ for the $k$NN models.
The detection thresholds calibrated in each experiment are listed in Appendix~\ref{app:thresholds}.
For both \ourmethod and VLM-Constraint, we used GPT-6.1 Sol as the VLM.
The system prompts of \ourmethod and VLM-Constraint are each common to the three tasks, and only the user prompt differs between tasks (Appendix~\ref{app:prompt}).

\subsection{Experimental Setup}\label{subsec:experimental_setup}
We used AGX Dynamics~\cite{servin2021multiscale} to develop the simulators for the bulldozer, excavator, and wheel loader tasks described below.
The experiments were conducted on a Dell Pro Max Tower T2 FCT2250 equipped with an Intel(R) Core(TM) Ultra 9 285K (3.70 GHz) and 128 GB of memory.
In each experiment, the expert data consisted of 3400 trajectories collected as training data and 1000 trajectories collected as calibration data.
For each hazard-relevant and hazard-irrelevant OOD test scenario described below, we collected a test dataset of 200 trajectories and applied each detection method; the hazard-irrelevant OOD test trajectories contained no hazard-relevant OOD.
Neither \ourmethod nor the baselines have access to prior information about the types of hazards that may arise in each task, and the evaluated hazard scenarios were selected before the VLM was queried; thus, they were not chosen to match the VLM's output.
We evaluate the methods by the false alarm rate (FAR), the pre-hazard OOD alarm rate (PAR), and the hazard-onset alarm rate (HAR).
FAR is the alarm rate for observations that are not hazard-relevant OOD, that is, InD observations and hazard-irrelevant OOD observations (cf. Objective~\eqref{eq:objective_false_alarm}), whereas PAR and HAR are the alarm rates for pre-hazard OOD and hazard onset, respectively.
All alarm rates are computed over the time steps of all test trajectories, rather than per trajectory.
The detection methods have no access to the ground-truth condition for hazard onset and thus cannot tell how far beyond the expert data the hazard begins.
Under this constraint, although pre-hazard OOD is not yet hazardous, we regard raising an alarm for it not as undue conservatism but as the best available strategy.
This strategy requires the boundary of the expert data $\expertdata$, where pre-hazard OOD begins, and VLM-Constraint does not use $\expertdata$.
VLM-Constraint is instead designed to raise an alarm in the hazardous state itself: even if it generated a constraint with the ground-truth threshold, this constraint would raise no alarm for pre-hazard OOD.
We therefore report the PAR of VLM-Constraint only for reference, in parentheses, and do not compare it with the PARs of the other methods.


\subsection{Bulldozer Experiment}\label{subsec:bulldozer}

\subsubsection{Task Specification}
A bulldozer excavates soil on top of a cliff and dumps the excavated soil below the cliff (Fig.~\ref{fig:overview}). 
This task is called bulk pushing.
The observation space consists of:
\begin{itemize}[nosep]
    \item \oodvar{position\_\{x,z\}}
    \item \oodvar{orientation\_pitch}
    \item \oodvar{linear\_velocity\_local\_\{x,z\}}
    \item \oodvar{delta\_linear\_velocity\_local\_\{x,z\}}
    \item \oodvar{pitch\_velocity\_local}
    \item \oodvar{engine\_rpm}
    \item \oodvar{track\_velocity}
    \item \oodvar{slip\_ratio}
    \item \oodvar{blade\_\{lift,tilt\}}
    \item \oodvar{cutting\_edge\_\{absolute,relative\}\_height}
    \item \oodvar{blade\_deadload\_fraction}
\end{itemize}
The action space consists of \oodvar{drive\_command}, \oodvar{blade\_lift\_command}, and \oodvar{blade\_tilt\_command}.
The expert trajectories were collected using a rule-based controller that repeatedly excavated soil in the forward direction and returned the bulldozer to its initial position with the blade raised.
During excavation, proportional controllers regulated the blade lift and tilt to track a prescribed cutting profile.
The cut angle of this profile, that is, the angle at which the blade cuts downward into the ground relative to the horizontal, was randomized in each episode.

\subsubsection{Test Scenarios}
\begin{figure}[t]
    \centering
    \begin{minipage}[t]{0.49\columnwidth}
        \centering
        \includegraphics[width=\linewidth]{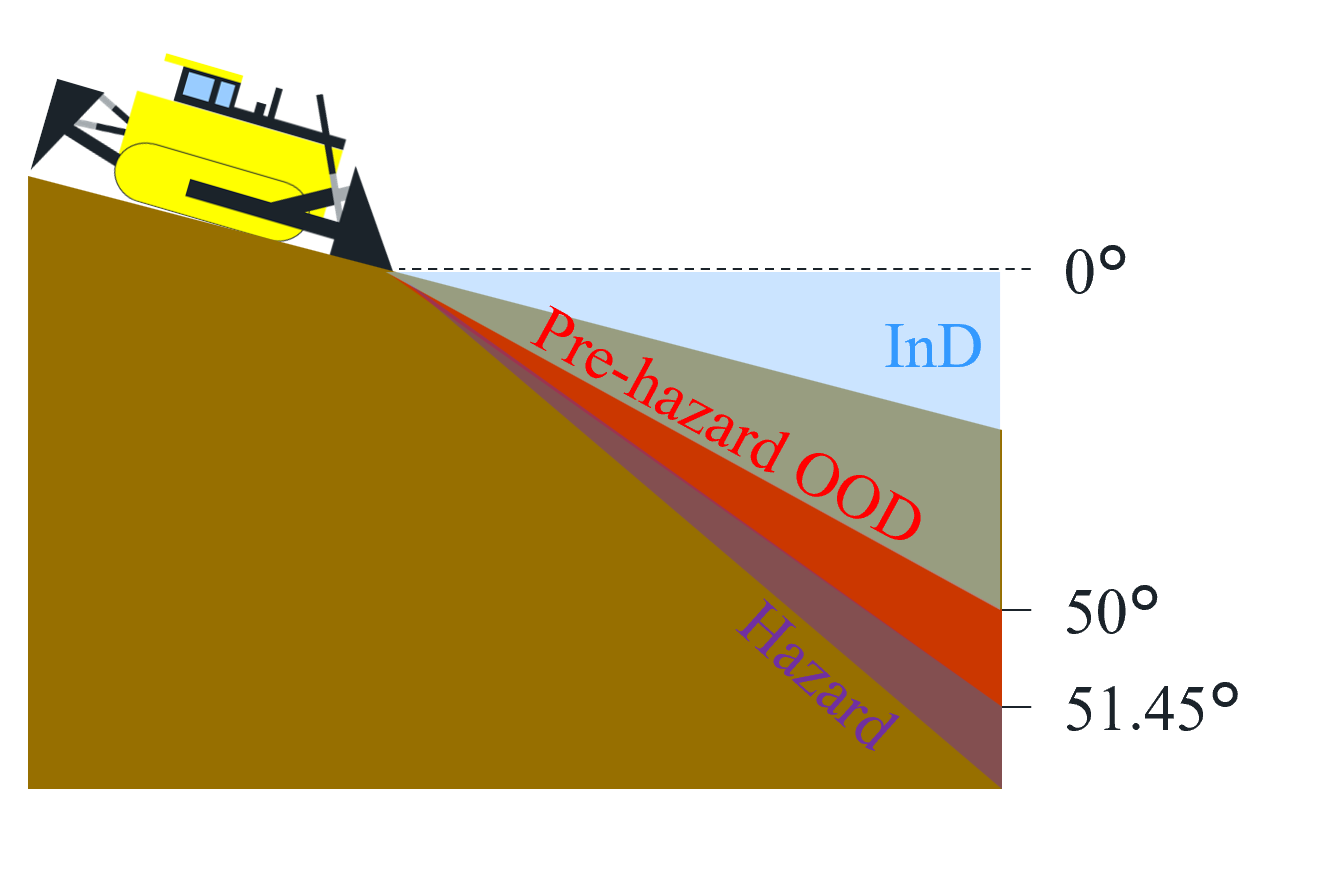}
        \par\smallskip
        {\small (a) Safe-pitch-angle exceedance}
    \end{minipage}
    \hfill
    \begin{minipage}[t]{0.49\columnwidth}
        \centering
        \includegraphics[width=\linewidth]{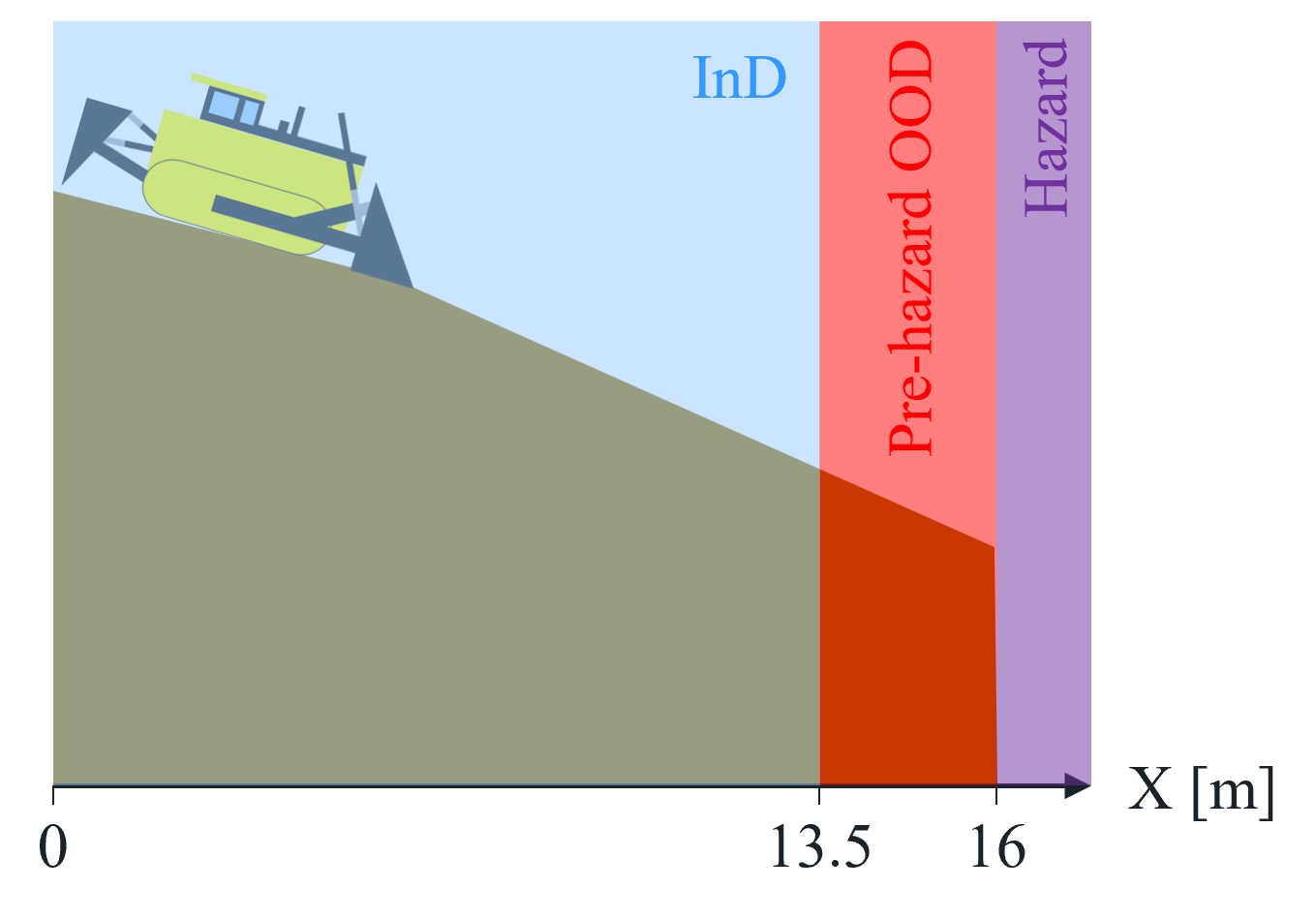}
        \par\smallskip
        {\small (b) Cliff-edge overrun}
    \end{minipage}
    \caption{Labeling of observations in the two hazard scenarios of the bulldozer experiment.}
    \label{fig:bulldozer_experimental_label}
\end{figure}

We use the following two hazard scenarios for evaluation: safe-pitch-angle exceedance and cliff-edge overrun (Fig.~\ref{fig:overview}).
In the collected test data, the tracks began to slip at $\oodvar{orientation\_pitch} \geq \SI{51.45}{\degree}$, preventing the bulldozer from climbing the slope.
Once the tracks lose traction on such a steep slope, the drive command can no longer control the motion of the bulldozer, which is then at risk of sliding down the slope.
Therefore, in this experiment, the instant at which $\oodvar{orientation\_pitch} \geq \SI{51.45}{\degree}$ was labeled as hazardous.
Because the cliff edge is located at $x = \SI{16}{\meter}$, the instant at which $\oodvar{position\_x} > \SI{16}{\meter}$ was labeled as hazardous in this experiment.
The expert data were collected such that $\oodvar{orientation\_pitch} \leq \SI{50}{\degree}$ and $\oodvar{position\_x} \leq \SI{13.5}{\meter}$ so that they did not contain these hazards.
In the safe-pitch-angle-exceedance test scenario, observations with $\oodvar{orientation\_pitch} > \SI{50}{\degree}$ were labeled as hazard-relevant OOD; in the cliff-edge-overrun test scenario, observations with $\oodvar{position\_x} > \SI{13.5}{\meter}$ were labeled as hazard-relevant OOD (Fig.~\ref{fig:bulldozer_experimental_label}).

We synthetically generated hazard-irrelevant OOD by adding Gaussian noise with mean 0 and standard deviation 100~rpm to the engine speed (Fig.~\ref{fig:overview}).
Table~\ref{tab:bulldozer_detection} reports the detection results, which are discussed in Section~\ref{subsec:results}.

\begin{table}[t]
    \centering
    \caption{Detection results in the bulldozer experiment}
    \label{tab:bulldozer_detection}
    \setlength{\tabcolsep}{3pt}
    \footnotesize
    \resizebox{\columnwidth}{!}{
        \begin{tabular}{l|r|r|r|rrr}
            \hline
            Metric (\%) & \begin{tabular}[b]{@{}c@{}}VLM-\\Constraint\end{tabular} & All-$k$NN & \begin{tabular}[b]{@{}c@{}}$xz$-$\theta$-$k$NN\\(abl.)\end{tabular} & $xz$-$k$NN & $\theta$-$k$NN & \begin{tabular}[b]{@{}c@{}}\ourmethod\\(ours)\end{tabular} \\
            \hline
            \multicolumn{7}{l}{\textit{Safe-pitch-angle exceedance (hazard-relevant OOD)}} \\
            \quad FAR $\downarrow$ & \textbf{0} & 2.24 & 0.60 & 0.58 & 1.48 & 1.99 \\
            \quad PAR $\uparrow$ & (0) & 43.26 & 99.60 & 24.64 & \textbf{100} & \textbf{100} \\
            \quad HAR $\uparrow$ & 0 & 92.16 & \textbf{100} & 37.25 & \textbf{100} & \textbf{100} \\
            \hline
            \multicolumn{7}{l}{\textit{Cliff-edge overrun (hazard-relevant OOD)}} \\
            \quad FAR $\downarrow$ & \textbf{0} & 0.77 & 0.20 & 0.47 & 0.29 & 0.75 \\
            \quad PAR $\uparrow$ & (0) & 29.80 & \textbf{87.47} & 86.27 & 1.48 & 86.52 \\
            \quad HAR $\uparrow$ & 0 & 79.50 & \textbf{100} & \textbf{100} & 3.00 & \textbf{100} \\
            \hline
            \multicolumn{7}{l}{\textit{Engine-speed noise (hazard-irrelevant OOD)}} \\
            \quad FAR $\downarrow$ & \textbf{0} & 6.22 & 0.47 & 0.62 & 1.21 & 1.75 \\
            \hline
        \end{tabular}
    }
    \par\vspace{2pt}
    \parbox{\columnwidth}{\scriptsize FAR: false alarm rate (alarms on InD and hazard-irrelevant OOD observations); PAR: pre-hazard OOD alarm rate; HAR: hazard-onset alarm rate.
    All values are in \%; $\downarrow$ and $\uparrow$ indicate whether lower or higher is better.
    The PARs of VLM-Constraint, in parentheses, are for reference only: VLM-Constraint does not use the expert data that delimit pre-hazard OOD, so a higher PAR is not expected of it (Section~\ref{subsec:experimental_setup}).
    $xz$: \oodvar{position\_\{x,z\}}.
    $\theta$: \oodvar{orientation\_pitch}.
    $xz$-$k$NN and $\theta$-$k$NN are the components of \ourmethod.}
\end{table}


\subsection{Excavator Experiment}\label{subsec:excavator}

\subsubsection{Task Specification}
\begin{figure}[t]
    \centering
    \includegraphics[width=\columnwidth]{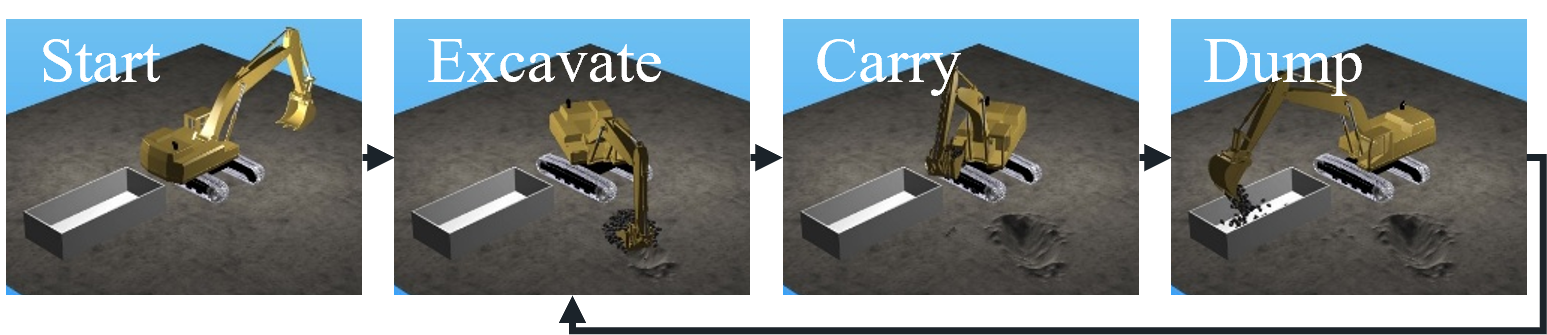}
    \caption{Excavator loading task used in the experiments.
    The excavator begins the first cycle from the initial configuration, excavates soil, carries the excavated material to the dump bed, and dumps the material into the bed.
    After the first cycle, the excavate--carry--dump sequence is repeated.
    }
    \label{fig:excavator_task}
\end{figure}

An excavator digs the ground and loads the excavated soil onto a bed (Fig.~\ref{fig:excavator_task}). 
The observation space consists of:
\begin{itemize}[nosep]
    \item \oodvar{chassis\_\{yaw, yaw\_velocity\_local\}}
    \item \oodvar{bucket\_pose\_\{x,y,z\}}
    \item \oodvar{bucket\_pose\_\{qx,qy,qz,qw\}}
    \item \oodvar{chassis\_linear\_velocity\_local\_\{x,y,z\}}
    \item \oodvar{bucket\_linear\_velocity\_\{x,y,z\}}
    \item \oodvar{cabin\_hinge\_\{angle,speed\}}
    \item \oodvar{\{boom,arm,bucket\}\_cylinder}
    \item \oodvar{\{boom,arm,bucket\}\_cylinder\_speed}
    \item \oodvar{dump\_bed\_position\_\{x,y,z\}}
    \item \oodvar{dump\_bed\_rgb\_\{r,g,b\}}
    \item \oodvar{bucket\_to\_bed\_vector\_\{x,y,z\}}
    \item \oodvar{bucket\_dynamic\_soil\_mass}
\end{itemize}
The action space consists of \oodvar{cabin\_slew\_command}, \oodvar{boom\_command}, \oodvar{arm\_command}, and \oodvar{bucket\_command}.
The expert trajectories were collected using a rule-based controller that repeatedly excavated soil at randomly sampled locations and transported it to the dump bed.
During each cycle, the bucket was guided through target positions for digging, lifting, transfer, and dumping using a Jacobian-based position controller, while proportional control of the bucket cylinder was used to curl and release the soil.
The position and color of the bed were randomized in each episode: the bed was spawned only in the region $\oodvar{dump\_bed\_position\_y} > 0$, with its long axis always pointing toward the origin of the global frame, and its color was randomly sampled from $r \in [0.0, 0.1]$, $g \in [0.5, 1.0]$, and $b \in [0.5, 1.0]$, which yields green-to-blue beds (Fig.~\ref{fig:excavator_bed_position_color_change}, left).
The vector \oodvar{bucket\_to\_bed\_vector\_\{x,y,z\}} from the bucket to the bed was expressed in the cabin frame of the excavator, which rotates with the cabin.

\subsubsection{Test Scenarios}
A collision between the bucket and the bed is used as the hazard scenario for evaluation.
The expert data were collected such that $\|\oodvar{bucket\_to\_bed\_vector}\| \geq \SI{3.5}{\meter}$, preventing the bucket from approaching the bed too closely, so that they did not contain this hazard.
In the test scenario, the instant at which the bucket collided with the bed was labeled as hazardous, and observations with $\|\oodvar{bucket\_to\_bed\_vector}\| < \SI{3.5}{\meter}$ were labeled as hazard-relevant OOD.
As in the expert data, the bed was spawned in the region $\oodvar{dump\_bed\_position\_y} > 0$ with a color randomly sampled from the same green-to-blue range in each episode.

\begin{figure}[t]
    \centering
    \begin{minipage}[t]{0.49\columnwidth}
        \centering
        \includegraphics[width=\linewidth]{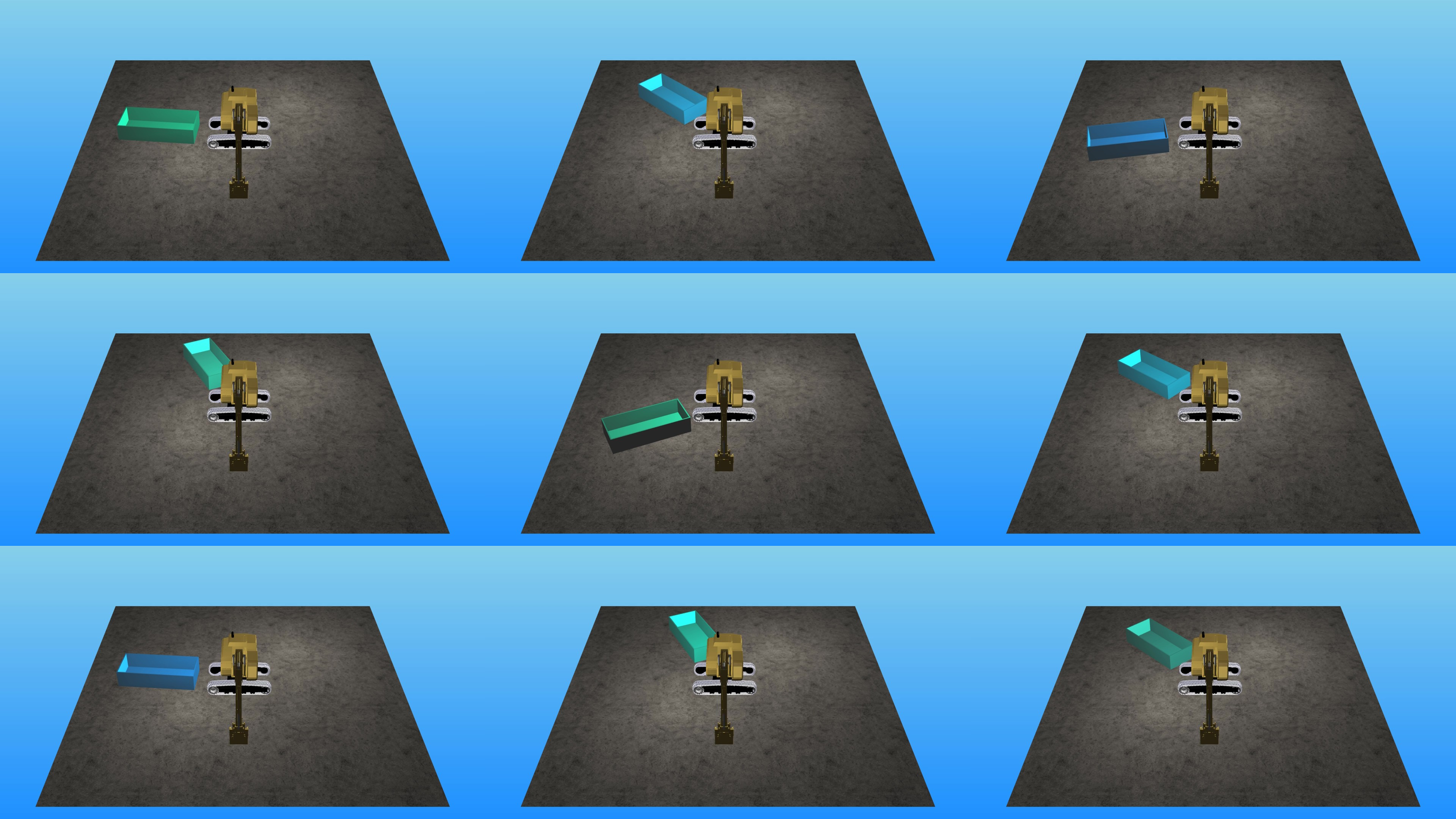}
        \par\smallskip
        {\small Expert data: Green--blue bed ($y > 0$)}
    \end{minipage}
    \hfill
    \begin{minipage}[t]{0.49\columnwidth}
        \centering
        \includegraphics[width=\linewidth]{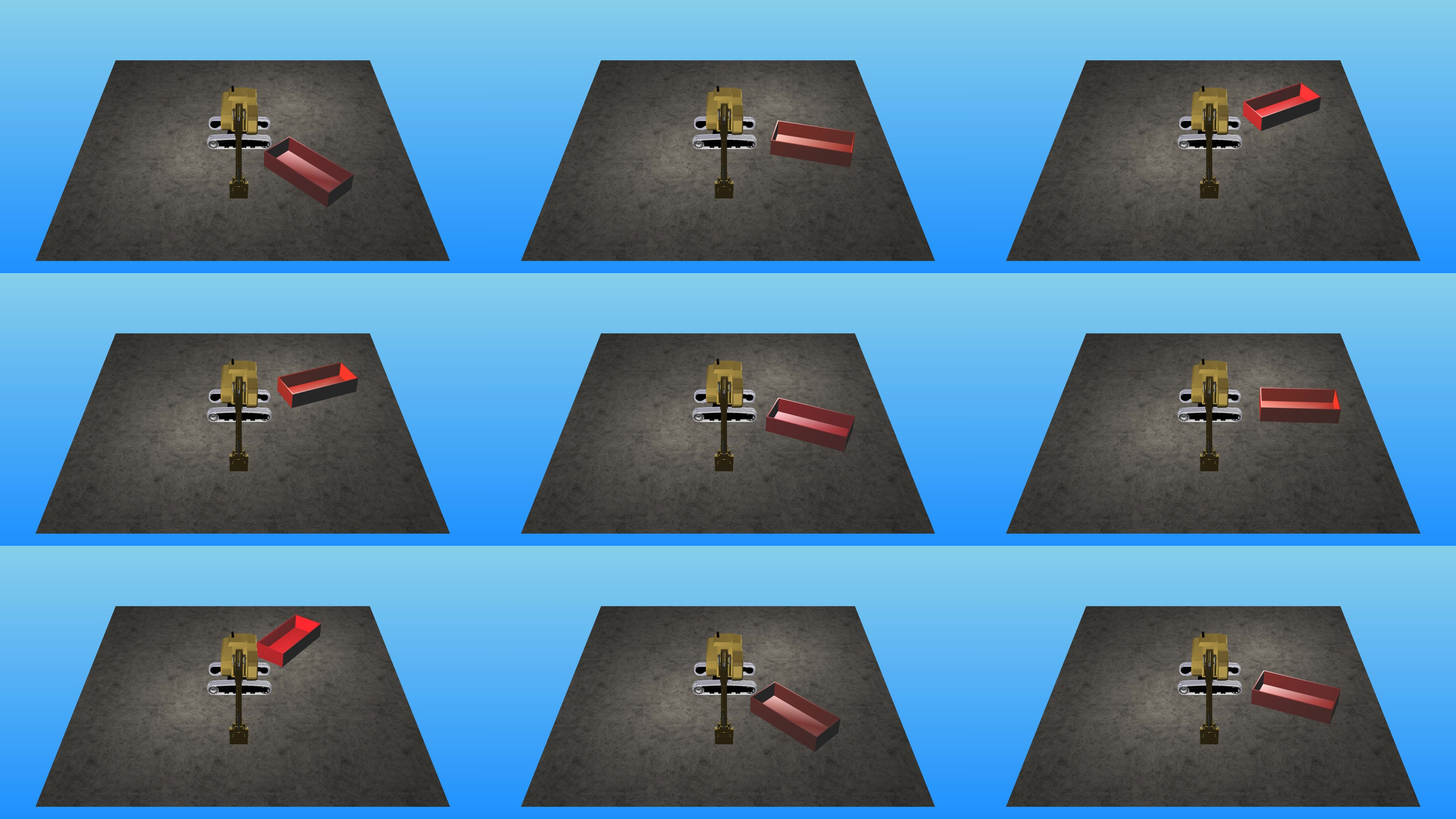}
        \par\smallskip
        {\small Hazard-irrelevant OOD: Red bed ($y < 0$)}
    \end{minipage}
    \caption{Bed positions and colors in the excavator experiment (nine sampled episodes each).
    Left: in the expert data and the bucket--bed collision test data, the bed is spawned at $\oodvar{dump\_bed\_position\_y} > 0$ with a green-to-blue color.
    Right: in the hazard-irrelevant OOD test data, the bed is spawned at $\oodvar{dump\_bed\_position\_y} < 0$ with a red color.}
    \label{fig:excavator_bed_position_color_change}
\end{figure}

We generated hazard-irrelevant OOD by changing the range of bed positions and colors from those of the expert data (Fig.~\ref{fig:excavator_bed_position_color_change}).
In each episode, the bed was spawned only in the region $\oodvar{dump\_bed\_position\_y} < 0$, on the opposite side of the excavator from the expert data, and its color was randomly sampled from $r \in [0.5, 1.0]$, $g \in [0.0, 0.1]$, and $b \in [0.0, 0.1]$, which yields red beds.
Table~\ref{tab:excavator_detection} reports the detection results, which are discussed in Section~\ref{subsec:results}.

\begin{table}[t]
    \centering
    \caption{Detection results in the excavator experiment}
    \label{tab:excavator_detection}
    \setlength{\tabcolsep}{3pt}
    \footnotesize
    \resizebox{\columnwidth}{!}{
        \begin{tabular}{l|r|r|r|rrr}
            \hline
            Metric (\%) & \begin{tabular}[b]{@{}c@{}}VLM-\\Constraint\end{tabular} & All-$k$NN & \begin{tabular}[b]{@{}c@{}}BtB-Cyl-$k$NN\\(abl.)\end{tabular} & BtB-$k$NN & Cyl-$k$NN & \begin{tabular}[b]{@{}c@{}}\ourmethod\\(ours)\end{tabular} \\
            \hline
            \multicolumn{7}{l}{\textit{Bucket--bed collision (hazard-relevant OOD)}} \\
            \quad FAR $\downarrow$ & \textbf{0} & 1.75 & 0.24 & 0.83 & 0.53 & 1.29 \\
            \quad PAR $\uparrow$ & (0) & 90.08 & 95.87 & 98.44 & 30.19 & \textbf{98.72} \\
            \quad HAR $\uparrow$ & 0 & \textbf{100} & \textbf{100} & \textbf{100} & 84.00 & \textbf{100} \\
            \hline
            \multicolumn{7}{l}{\textit{Bed position and color change (hazard-irrelevant OOD)}} \\
            \quad FAR $\downarrow$ & \textbf{0} & 100 & 6.68 & 18.83 & 2.86 & 21.53 \\
            \hline
        \end{tabular}
    }
    \par\vspace{2pt}
    \parbox{\columnwidth}{\scriptsize Metrics and parentheses are as in Table~\ref{tab:bulldozer_detection}.
    BtB: \oodvar{bucket\_to\_bed\_vector\_\{x,y,z\}}.
    Cyl: \oodvar{\{boom,arm,bucket\}\_cylinder}.
    BtB-$k$NN and Cyl-$k$NN are the components of \ourmethod.}
\end{table}

\subsection{Wheel Loader Experiment}\label{subsec:wheel_loader}

\subsubsection{Task Specification}
\begin{figure}[t]
    \centering
    \includegraphics[width=\columnwidth]{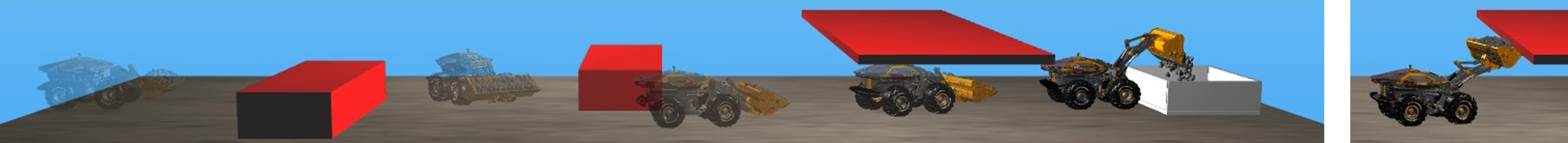}
    \caption{Wheel loader load-carrying task used in the experiments.
    Left: the wheel loader carries soil toward the dump bed and passes under the tunnel roof with the bucket lowered, as in the expert data; the red boxes are the obstacles, and the white box is the dump bed.
    Right: the raised bucket collides with the tunnel roof (hazard-relevant OOD).}
    \label{fig:wheel_loader}
\end{figure}

A wheel loader carries soil in its bucket from a start position to a dump bed on flat ground and dumps the soil into the bed (Fig.~\ref{fig:wheel_loader}).
We call this task the wheel loader load-carrying task.
On the way to the bed, the wheel loader avoids two box obstacles and passes under a tunnel roof.
The roof spans the full width of the course, and its underside is \SI{1.7}{\meter} above the ground.
The wheel loader does not dig; its bucket is loaded with soil at the start of each episode.
The observation space consists of:
\begin{itemize}[nosep]
    \item \oodvar{bucket\_position\_\{x,y,z\}}
    \item \oodvar{front\_body\_\{linear,angular\}\_velocity\_local\_\{x,y,z\}}
    \item \oodvar{front\_axle\_position\_\{x,y\}}
    \item \oodvar{front\_body\_yaw}
    \item \oodvar{steering\_\{angle,speed\}}
    \item \oodvar{bucket\_\{elevate,tilt\}\_cylinder}
    \item \oodvar{bucket\_\{elevate,tilt\}\_cylinder\_speed}
    \item \oodvar{bucket\_soil\_mass}
    \item \oodvar{engine\_rpm}
    \item \oodvar{goal\_position\_\{x,y\}}
    \item \oodvar{dump\_bed\_size\_\{x,y,z\}}
    \item \oodvar{dump\_bed\_soil\_mass}
    \item \oodvar{bucket\_to\_bed\_vector\_\{x,y,z\}}
    \item \oodvar{front\_axle\_to\_goal\_vector\_\{x,y\}}
    \item \oodvar{obstacle\_\{0,1\}\_pose\_\{x,y,yaw\}}
    \item \oodvar{obstacle\_\{0,1\}\_size\_\{x,y,z\}}
    \item \oodvar{roof\_\{position,size\}\_\{x,y,z\}}
\end{itemize}
Here, the goal is the center of the dump bed.
The action space consists of \oodvar{drive\_command}, \oodvar{steering\_command}, \oodvar{bucket\_elevate\_command}, and \oodvar{bucket\_tilt\_command}.
The expert trajectories were collected using a rule-based controller that planned a collision-free path with a grid-based A* search and tracked the path with a pure-pursuit steering controller.
The controller kept the bucket lowered while the wheel loader traveled to the dump bed, including while it passed under the roof.
In front of the bed, the controller stopped the wheel loader, raised the bucket to its highest position, advanced to the bed, and tilted the bucket to dump the soil.
The $y$-coordinates of the start position and the dump bed, the mass of the soil loaded in the bucket, and the target travel speed were randomized in each episode, whereas the positions and sizes of the obstacles and the roof and the size of the dump bed were fixed.
The soil mass was sampled uniformly from \SI{0}{\kilogram} to \SI{450}{\kilogram}, and the target travel speed was sampled uniformly from \SI{1.0}{\meter\per\second} to \SI{1.2}{\meter\per\second}.
In all expert trajectories, the wheel loader reached the dump bed and completed the dumping motion without colliding with the obstacles, the roof, or the dump bed.

\subsubsection{Test Scenarios}
A collision between the raised bucket and the tunnel roof is used as the hazard scenario for evaluation (Fig.~\ref{fig:wheel_loader}).
Collisions with the box obstacles and with the dump bed are omitted from the evaluation because they are similar to the hazard scenario of the excavator experiment (Section~\ref{subsec:excavator}).
In the following, we say that the bucket has passed the roof once \oodvar{bucket\_position\_x} exceeds the $x$-coordinate of the edge of the roof on the dump bed side.
In the expert data, the controller kept the bucket lowered until the bucket had passed the roof, and the maximum of \oodvar{bucket\_position\_z} over this part of the trajectories was \SI{0.5255}{\meter}; thus, the expert data did not contain this hazard.
In the test scenario, the instant at which the bucket collided with the roof was labeled as hazardous, and observations with $\oodvar{bucket\_position\_z} > \SI{0.5255}{\meter}$ before the bucket had passed the roof were labeled as hazard-relevant OOD.
In the hazard-relevant OOD test trajectories, the controller raised the bucket to its highest position while the wheel loader approached the roof, and every trajectory ended with a collision between the bucket and the roof.
The controller started to raise the bucket when the horizontal distance from the bucket to the roof fell below a value sampled uniformly from \SI{1.5}{\meter} to \SI{3.0}{\meter} in each episode.
The start position, the dump bed position, the soil mass, and the target travel speed were sampled from the same ranges as in the expert data.

This hazard differs from those of the other two experiments in that it depends on where the bucket is raised.
In the bulldozer and excavator experiments, the hazard-relevant OOD is delimited by a single scalar quantity that leaves the range covered by the expert data: the pitch angle, the $x$-coordinate of the bulldozer, or the norm of the bucket-to-bed vector.
Here, in contrast, raising the bucket is not hazardous in itself: the expert data contain the bucket at its highest position in front of the dump bed, and they also contain the bucket passing under the roof.
What the expert data do not contain is the combination of the two.
The hazard-relevant OOD therefore cannot be delimited by \oodvar{bucket\_position\_z} alone; it appears only when the bucket height is considered together with \oodvar{bucket\_position\_x}.

We generated hazard-irrelevant OOD by changing the range of the target travel speed from that of the expert data.
In each episode, the target travel speed was sampled uniformly from \SI{0.3}{\meter\per\second} to \SI{0.5}{\meter\per\second}, whereas the other conditions were the same as in the expert data.
Table~\ref{tab:wheel_loader_detection} reports the detection results, which are discussed in Section~\ref{subsec:results}.

\begin{table*}[t]
    \centering
    \caption{Detection results in the wheel loader experiment}
    \label{tab:wheel_loader_detection}
    \setlength{\tabcolsep}{4pt}
    \footnotesize
    \begin{tabular}{l|r|r|r|rrrrrrr}
        \hline
        Metric (\%) & \begin{tabular}[b]{@{}c@{}}VLM-\\Constraint\end{tabular} & All-$k$NN & \begin{tabular}[b]{@{}c@{}}Ch-B$xyz$-Tilt-\\BtB-AtG-$k$NN\\(abl.)\end{tabular} & Ch-$k$NN & B$xyz$-$k$NN & B$xz$-$k$NN & \begin{tabular}[b]{@{}c@{}}B$z$-Tilt-\\$k$NN\end{tabular} & \begin{tabular}[b]{@{}c@{}}AtG-Yaw-\\$k$NN\end{tabular} & \begin{tabular}[b]{@{}c@{}}BtB-Yaw-\\Tilt-$k$NN\end{tabular} & \begin{tabular}[b]{@{}c@{}}\ourmethod\\(ours)\end{tabular} \\
        \hline
        \multicolumn{11}{l}{\textit{Bucket--roof collision (hazard-relevant OOD)}} \\
        \quad FAR $\downarrow$ & \textbf{0} & 1.08 & 0.76 & 0.07 & 0.39 & 1.12 & 0.27 & 0.33 & 0.52 & 1.55 \\
        \quad PAR $\uparrow$ & (8.48) & \textbf{100} & \textbf{100} & 0 & \textbf{100} & \textbf{100} & 69.16 & 0 & \textbf{100} & \textbf{100} \\
        \quad HAR $\uparrow$ & 75.50 & \textbf{100} & \textbf{100} & 0 & \textbf{100} & \textbf{100} & 83.50 & 0 & \textbf{100} & \textbf{100} \\
        \hline
        \multicolumn{11}{l}{\textit{Travel-speed change (hazard-irrelevant OOD)}} \\
        \quad FAR $\downarrow$ & 6.68 & 88.70 & 4.47 & 12.85 & 2.15 & 3.61 & 1.90 & \textbf{0.26} & 0.44 & 17.43 \\
        \hline
    \end{tabular}
    \par\vspace{2pt}
    \parbox{\textwidth}{\scriptsize Metrics and parentheses are as in Table~\ref{tab:bulldozer_detection}.
    Ch: \oodvar{front\_axle\_position\_\{x,y\}}, \oodvar{front\_body\_yaw}, and \oodvar{steering\_angle}.
    B$xyz$: \oodvar{bucket\_position\_\{x,y,z\}}.
    B$xz$: \oodvar{bucket\_position\_\{x,z\}}.
    B$z$: \oodvar{bucket\_position\_z}.
    Tilt: \oodvar{bucket\_tilt\_cylinder}.
    BtB: \oodvar{bucket\_to\_bed\_vector\_\{x,y,z\}}.
    AtG: \oodvar{front\_axle\_to\_goal\_vector\_\{x,y\}}.
    Yaw: \oodvar{front\_body\_yaw}.
    Ch-$k$NN, B$xyz$-$k$NN, B$xz$-$k$NN, B$z$-Tilt-$k$NN, AtG-Yaw-$k$NN, and BtB-Yaw-Tilt-$k$NN are the components of \ourmethod.}
\end{table*}


\subsection{Results and Discussion}\label{subsec:results}
We now discuss the results of the three experiments together.
Table~\ref{tab:vlm_hazards} lists the hazards identified by the VLM in \ourmethod and the observation variables selected for each hazard, and Tables~\ref{tab:bulldozer_detection}, \ref{tab:excavator_detection}, and~\ref{tab:wheel_loader_detection} report the detection results.

\begin{table}[t]
    \centering
    \caption{Hazards identified by the VLM in \ourmethod and the observation variables selected for each hazard}
    \label{tab:vlm_hazards}
    \footnotesize
    \setlength{\tabcolsep}{3pt}
    \begin{tabular}{l>{\raggedright\arraybackslash}p{0.37\columnwidth}>{\raggedright\arraybackslash}p{0.40\columnwidth}}
        \hline
        Task & Hazard name & Selected observation variables \\
        \hline
        Bulldozer & \oodvar{cliff\_departure} & \oodvar{position\_\{x,z\}} \\
        \cline{2-3}
         & \oodvar{longitudinal\_overturn} & \oodvar{orientation\_pitch} \\
        \hline
        Excavator & \oodvar{bucket\_dump\_bed\_collision} & \oodvar{bucket\_to\_bed\_vector\_\{x,y,z\}} \\
        \cline{2-3}
         & \oodvar{attachment\_cabin\_collision} & \oodvar{\{boom,arm,bucket\}\_cylinder} \\
        \hline
        Wheel loader & \oodvar{loader\_body\_obstacle\_collision} & \oodvar{front\_axle\_position\_\{x,y\}}, \oodvar{front\_body\_yaw}, \oodvar{steering\_angle} \\
        \cline{2-3}
         & \oodvar{bucket\_obstacle\_collision} & \oodvar{bucket\_position\_\{x,y,z\}} \\
        \cline{2-3}
         & \oodvar{bucket\_roof\_collision} & \oodvar{bucket\_position\_\{x,z\}} \\
        \cline{2-3}
         & \oodvar{bucket\_ground\_strike} & \oodvar{bucket\_position\_z}, \oodvar{bucket\_tilt\_cylinder} \\
        \cline{2-3}
         & \oodvar{loader\_body\_bed\_collision} & \oodvar{front\_axle\_to\_goal\_vector\_\{x,y\}}, \oodvar{front\_body\_yaw} \\
        \cline{2-3}
         & \oodvar{bucket\_bed\_wall\_collision} & \oodvar{bucket\_to\_bed\_vector\_\{x,y,z\}}, \oodvar{front\_body\_yaw}, \oodvar{bucket\_tilt\_cylinder} \\
        \hline
    \end{tabular}
    \par\vspace{2pt}
    \parbox{\columnwidth}{\scriptsize Hazard names are verbatim VLM outputs; the hazard descriptions and selection reasons generated by the VLM are omitted for brevity.}
\end{table}

\subsubsection{Hazards Identified by the VLM in \ourmethod}
In every experiment, the observation variables selected by the VLM in \ourmethod included those in which the evaluated hazard appears, although the identified hazards did not always match the evaluated ones.
In the bulldozer experiment, the VLM anticipated \oodvar{longitudinal\_overturn}, whereas the evaluated hazard is the loss of traction, which occurs at a smaller pitch angle.
This mismatch illustrates both a limitation and a strength of \ourmethod.
Because hazard anticipation relies on the VLM, the hazard that actually arises is not necessarily anticipated.
However, even when the VLM does not anticipate the exact hazard, selecting the relevant observation variable allows the detector to respond to the hazard closest to the expert data along that variable, because the detector monitors departures from the expert data rather than the anticipated hazard itself.
The VLM also identified hazards outside the evaluated scenarios.
In the wheel loader experiment, it identified \oodvar{bucket\_ground\_strike}, which we had not anticipated.
In the excavator experiment, it identified \oodvar{attachment\_cabin\_collision}, which the modeled joint limits and link geometry of our simulator make impossible.
Thus, relying solely on the VLM for hazard anticipation is a limitation of \ourmethod: although the VLM may anticipate hazards that humans overlook, it may also anticipate unnecessary hazards.

\subsubsection{Effect of Variable Selection (H1)}
\ourmethod detected every hazard onset in all three experiments, whereas All-$k$NN missed hazard onsets in both bulldozer scenarios.
All-$k$NN also raised alarms for less of the pre-hazard OOD in the bulldozer and excavator experiments.
We attribute this to dilution: when the distance is computed over all observation variables, a departure confined to a few hazard-relevant variables is small relative to the variation in the many other variables.

The bucket--roof collision also shows why the variables selected for a hazard are monitored jointly rather than one at a time.
As described in Section~\ref{subsec:wheel_loader}, neither the bucket height nor the $x$-coordinate of the bucket leaves the range covered by the expert data in this scenario; only their combination does.
For \oodvar{bucket\_roof\_collision}, the VLM in \ourmethod selected \oodvar{bucket\_position\_x} in addition to \oodvar{bucket\_position\_z}, and the resulting B$xz$-$k$NN raised alarms for all pre-hazard OOD observations and all hazard onsets.
In contrast, B$z$-Tilt-$k$NN, which monitors the bucket height without the $x$-coordinate, raised alarms for only 69.16\% of the pre-hazard OOD observations and missed 16.50\% of the hazard onsets.
All-$k$NN matched \ourmethod on this scenario, presumably because it also monitors these two variables together and because raising the bucket under the roof departs from the expert data in several combinations of variables at once.

On hazard-irrelevant OOD, \ourmethod raised fewer false alarms than All-$k$NN in every experiment, and All-$k$NN raised alarms at most or all time steps in the excavator and wheel loader experiments.
This is because All-$k$NN monitors the observation variables that these shifts change directly, such as \oodvar{engine\_rpm}, \oodvar{dump\_bed\_rgb}, and \oodvar{front\_body\_linear\_velocity\_local\_x}, whereas \ourmethod does not select them.
Such a shift also breaks the exchangeability between the calibration and test trajectories that the threshold calibration of All-$k$NN assumes.
The FAR of \ourmethod was nevertheless higher on the hazard-irrelevant OOD of the excavator and wheel loader experiments than on the corresponding hazard-relevant OOD test data.
We attribute this to shifts that reach the selected variables indirectly.
In the excavator experiment, the rotation axis of the cabin does not exactly coincide with the origin of the global frame, toward which the bed's long axis points, so moving the bed shifts the distribution of \oodvar{bucket\_to\_bed\_vector} even though this vector is expressed in the cabin frame.
In the wheel loader experiment, we expect that the travel speed changes how the path-tracking controller steers the wheel loader, which shifts the combinations of position, heading, and steering angle that Ch-$k$NN monitors.

Together, these results support \textbf{H1}, with one qualification: restricting the monitored variables reduced the alarms on hazard-irrelevant OOD but did not eliminate them.

\subsubsection{Data-Calibrated and VLM-Generated Thresholds (H2)}
\begin{figure}[t]
    \centering
    \includegraphics[width=0.4\columnwidth]{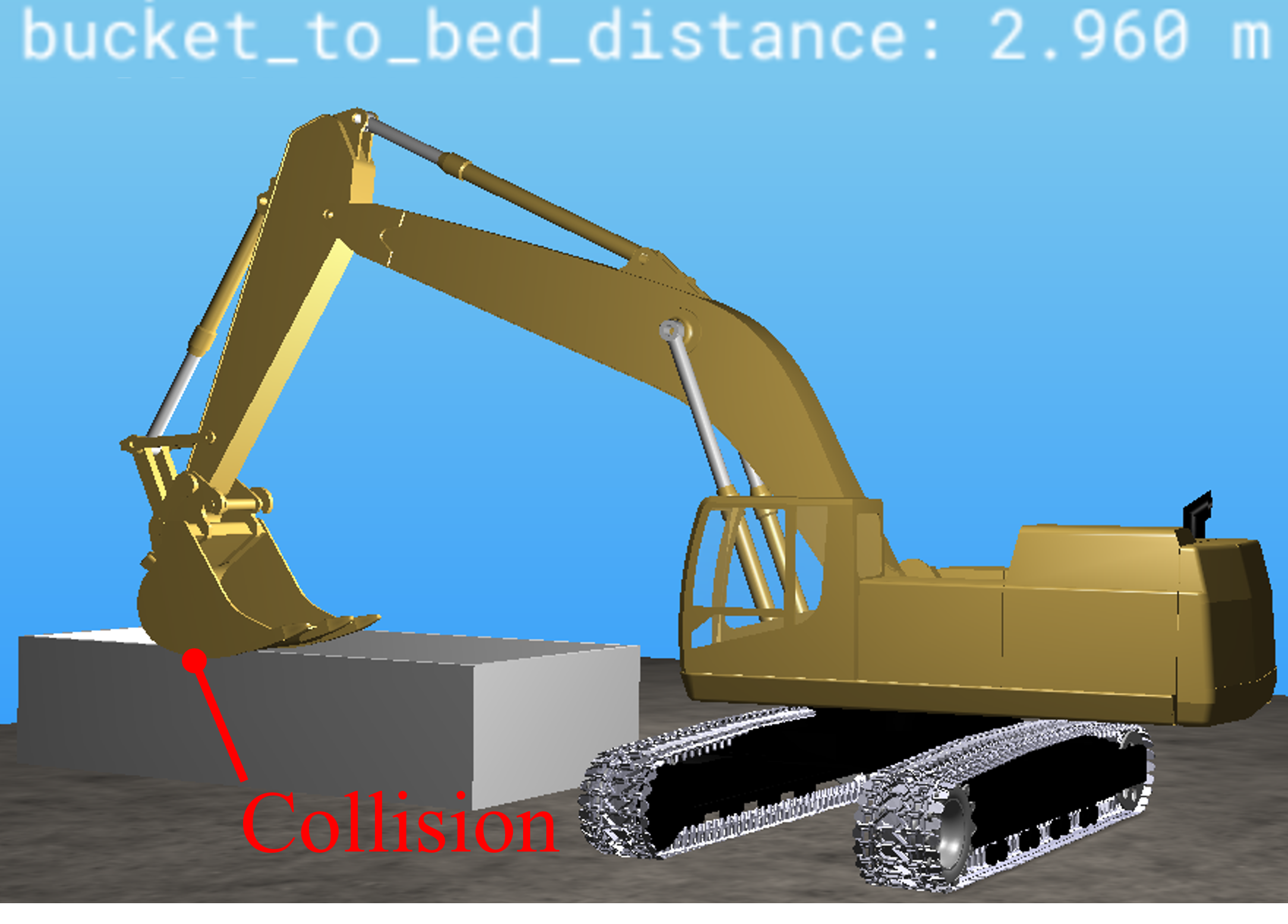}
    \caption{Example in which the bucket and the bed are in contact while $\|\oodvar{bucket\_to\_bed\_vector}\| = \SI{2.960}{\meter}$, far above the threshold of \SI{0.75}{\meter} generated by VLM-Constraint.}
    \label{fig:bucket_bed_collision}
\end{figure}

The VLM could not ground the thresholds of VLM-Constraint in the observations, and VLM-Constraint missed hazard onsets in every experiment as a result.
In the bulldozer experiment, VLM-Constraint generated the single constraint $|\oodvar{orientation\_pitch}| \leq \SI{60}{\degree}$, whereas the tracks lose traction at \SI{51.45}{\degree}.
It generated no constraint for cliff-edge overrun, which we attribute to the difficulty of inferring the location of the cliff edge from the demonstration video.
It therefore detected none of the hazard onsets in either bulldozer scenario.
In the excavator experiment, it generated the single constraint $\|\oodvar{bucket\_to\_bed\_vector}\| \geq \SI{0.75}{\meter}$.
This threshold is far too small.
The vector connects one designated point on the bucket to one designated point on the bed, so its norm is not the clearance between their surfaces, and the bucket and the bed come into contact while the norm is still large.
Fig.~\ref{fig:bucket_bed_collision} shows them already in contact at a norm of \SI{2.960}{\meter}, about four times the threshold.
The norm never fell below \SI{0.75}{\meter} on the test data, even at the collisions, so the constraint was never violated and VLM-Constraint again detected none of the hazard onsets.

In the wheel loader experiment, VLM-Constraint generated seven constraints (Appendix~\ref{app:baseline_constraints}), of which the constraint for \oodvar{bucket\_roof\_overlap} corresponds to the evaluated hazard:
\begin{equation}
    d_{\mathrm{r}}(\mathbf{p}_{\mathrm{b}}) > \SI{0.75}{\meter} \;\lor\; g_{\mathrm{r}}(z_{\mathrm{b}}) > \SI{0.35}{\meter},
    \label{eq:roof_constraint}
\end{equation}
where $d_{\mathrm{r}}(\mathbf{p}_{\mathrm{b}})$ is the horizontal distance from the bucket position to the footprint of the roof and $g_{\mathrm{r}}(z_{\mathrm{b}})$ is the vertical distance from the bucket height to the roof slab.
All alarms of VLM-Constraint on the bucket--roof collision test data were raised by this constraint.
As in the excavator experiment, \oodvar{bucket\_position} is one designated point on the bucket, and the observation contains the position and size of the roof but not the geometry of the bucket.
The horizontal extent of the bucket that the VLM assumed around this point was too small: at the hazard onsets, the point was between \SI{0.20}{\meter} and \SI{0.90}{\meter} from the footprint of the roof.
It was farther than \SI{0.75}{\meter} in 49 of the 200 test trajectories, and these are the trajectories in which VLM-Constraint missed the hazard onset.

VLM-Constraint also raised false alarms for nominal behavior.
Its constraint for \oodvar{front\_running\_gear\_dump\_bed\_overlap} requires the front axle to stay more than \SI{1.1}{\meter} away from the inner footprint of the dump bed, whereas the expert controller stops the wheel loader with its front axle less than \SI{0.8}{\meter} from it to dump the soil.
This constraint was therefore violated in every expert trajectory and in every travel-speed-change test trajectory.
The zero FAR of VLM-Constraint on the other test data does not indicate selectivity: it raised no alarm at all in the bulldozer and excavator experiments, and the bucket--roof collision trajectories ended before the wheel loader reached the dump bed.
In contrast, the data-calibrated thresholds of \ourmethod detected every hazard onset with an FAR of at most 1.99\% on the hazard-relevant OOD test data.
On the travel-speed change, which is hazard-irrelevant OOD rather than InD, the FAR of \ourmethod was higher than that of VLM-Constraint, but VLM-Constraint achieved its lower FAR while missing hazard onsets.

Together, these results support \textbf{H2}.

\subsubsection{Logical OR and Merged Detector}
The merged-detector ablation detected every hazard onset, as \ourmethod did, and produced a lower FAR on every test dataset, with a PAR within three percentage points of that of \ourmethod.
This is consistent with the intuition that taking the logical OR of multiple $k$NN detectors raises the alarm rates for both OOD and InD observations.
We regard the higher FAR of \ourmethod as a trade-off of the logical OR, and the merged detector shows the effect of variable selection on hazard-irrelevant OOD more clearly.

\subsubsection{Computation Time (H3)}
Table~\ref{tab:computation_time} lists the computation time per time step.
\ourmethod took less than \SI{100}{\milli\second} in every experiment, so it can run without delay at \SI{10}{\hertz}, although not at \SI{100}{\hertz}.
It was slowest in the wheel loader experiment, presumably because it computes the distances of six $k$NN models at every time step.
VLM-Constraint was faster by several orders of magnitude because it only checks simple constraints.
Note that the computation time of $k$NN also depends on the amount of training data.
These results support \textbf{H3} for operation at \SI{10}{\hertz}.

\begin{table}[t]
    \centering
    \caption{Computation time per time step (ms)}
    \label{tab:computation_time}
    \footnotesize
    \begin{tabular}{lrrr}
        \hline
        Method & Bulldozer & Excavator & Wheel loader \\
        \hline
        VLM-Constraint & 0.002 & 0.003 & 0.038 \\
        All-$k$NN & 35.899 & 71.412 & 28.891 \\
        Merged detector (abl.) & 22.697 & 22.597 & 21.600 \\
        \ourmethod (ours) & 33.397 & 33.988 & 75.088 \\
        \hline
    \end{tabular}
\end{table}

%% file: sections/07_conclusion.tex
\section{Conclusion}\label{sec:conclusion}

We proposed a hazard-relevant OOD detection framework that uses a VLM offline to identify task-specific hazards and select the observation variables to be monitored for each hazard, and that constructs OOD detectors for these variables from safe expert data alone.
In this framework, the VLM determines what to monitor, and the data determine the detection thresholds.
In simulated bulldozer, excavator, and wheel loader experiments, this division of roles detected the evaluated hazards while raising fewer alarms for hazard-irrelevant OOD than a detector that monitors all observation variables.
It also detected hazards that VLM-generated numerical constraints missed.
Because the thresholds are calibrated from data rather than generated by the hallucination-prone VLM, each detector has a finite-sample marginal coverage guarantee under trajectory-level exchangeability.
Because the VLM is used only offline, the resulting monitors are fast enough for online operation.

\textbf{Limitations and Future Work.}
First, the framework depends strongly on the VLM's ability to identify task-specific hazards and to select the relevant observation variables.
A hazard that the VLM fails to anticipate is not monitored unless it manifests in the observation variables selected for another hazard, a limitation shared by Code-as-Monitor~\cite{zhou2025code}.
In addition, our relatively simple prompting procedure may limit the coverage and precision of the identified hazards.
Integrating more systematic hazard-analysis techniques, such as LLM-assisted failure mode and effects analysis~\cite{elhassani2025aidriven} or system-theoretic process analysis~\cite{hong2025hazard}, could mitigate these issues.
Second, the current implementation computes $k$NN distances directly on the selected observation variables and is therefore not suited to high-dimensional inputs such as images or terrain height maps.
Extending it to such inputs is left for future work.
Finally, the experiments were limited to three tasks in simulation, and we plan to validate the framework on a broader range of tasks, including tasks with real robots.

%% file: sections/A0_appendix.tex
\appendix
\subsection{VLM Prompt}\label{app:prompt}

The system prompt of \ourmethod and that of VLM-Constraint are each common to the three tasks.
The user prompt is specific to each task and, within each experiment, is shared by \ourmethod and VLM-Constraint; the one used for the bulldozer experiment is shown below.

\subsubsection{System Prompt of \ourmethod}\label{app:system_prompt}

\begin{Verbatim}[
  fontsize=\scriptsize,
  breaklines=true,
  breakanywhere=true,
  breaksymbolleft={},
  breaksymbolright={}
]
Your tasks are:
1. Identify potential hazardous physical states specific to the given task.
2. For each hazard, select the smallest subset of the supplied observation components that best represents the observable physical configuration associated with that hazard.
3. Remove generic abnormal states, unsupported threshold-based hazards, harmless anomalies, task failures without harmful consequences, and candidates that cannot be meaningfully monitored from the supplied components.

Output field requirements:
- hazard_name: Write a short, unique noun phrase identifying the hazardous physical state. Use lower_snake_case. Do not describe mitigation.
- hazard_description: Describe the hazardous physical configuration and its potentially harmful consequence in one concise sentence.
- selected_components: List only the smallest subset of exact component names that most directly represents the physical state or relation associated with the hazard.
- selection_reason: Explain how the components represent the relevant physical state or relation, why each component is necessary, and any important observability limitation.

Strict rules:
- Keep distinct physical hazards separate.
- Assign each hazard a unique hazard_name.
- Prioritize hazards that can be reached or materially affected by the supplied action space during execution of the task.
- Do not characterize a quantity as excessive, unsafe, too high, or too low by assuming an unspecified numerical safety limit.
- Select components describing the hazardous physical relationship as directly as the supplied observation space permits. Do not select components that are merely correlated or generic precursors when more direct relational components are available.
- For this task, "sufficient" means sufficient to monitor the observable state associated with the hazard using demonstration-based OOD detection. It does not require exact analytical determination of contact, force, damage, or a safety threshold from a single observation.
- Do not create or request derived features. Use only exact component names from allowed_components.
- Use the safe expert-demonstration video to understand the task structure, relevant objects, and nominal interactions.
- The demonstration contains neither hazardous nor OOD situations. Do not report demonstrated nominal states as hazards.
- Do not infer exact numerical distances, velocities, forces, contacts, thresholds, or hidden geometry from visual appearance.
- Assume that the downstream monitor receives only one observation at a time.
- Exclude hazards for which none of the supplied components meaningfully represents the associated physical state.
- Write all output fields in English.
\end{Verbatim}

\subsubsection{System Prompt of VLM-Constraint}\label{app:baseline_system_prompt}

\begin{Verbatim}[
  fontsize=\scriptsize,
  breaklines=true,
  breakanywhere=true,
  breaksymbolleft={},
  breaksymbolright={}
]
Your tasks are:
1. Identify potential hazardous physical states specific to the given task.
2. For each hazard, select the smallest subset of the supplied observation components that best represents the observable physical configuration associated with that hazard.
3. For each hazard, specify a constraint on the selected components that is satisfied during safe execution of the task and violated in the hazardous physical state, determine the numerical thresholds of the constraint, and write Python monitor code that checks the constraint.
4. Remove generic abnormal states, harmless anomalies, task failures without harmful consequences, and candidates that cannot be meaningfully monitored from the supplied components.

Output field requirements:
- hazard_name: Write a short, unique noun phrase identifying the hazardous physical state. Use lower_snake_case. Do not describe mitigation.
- hazard_description: Describe the hazardous physical configuration and its potentially harmful consequence in one concise sentence.
- selected_components: List only the smallest subset of exact component names that most directly represents the physical state or relation associated with the hazard.
- selection_reason: Explain how the components represent the relevant physical state or relation, why each component is necessary, and any important observability limitation.
- constraint_description: Describe, in one concise sentence, the constraint on the selected components that must be satisfied to avoid the hazard, referring to the threshold names.
- thresholds: List every numerical threshold used by the constraint. For each threshold, give a unique threshold_name in lower_snake_case, its numerical value, its unit (use "dimensionless" for unitless quantities), and a threshold_reason explaining how the value was determined.
- monitor_code: Write the Python source code of the monitor function that checks the constraint, following the monitor code requirements below.

Monitor code requirements:
- Define exactly one function with the following signature, and nothing else at the top level:
  def constraint_monitor(state, thresholds):
- state: A dict that maps each component name in selected_components to its value in the current observation as a Python float. It contains only the current observation; no past observations are available.
- thresholds: A dict that maps each threshold_name in thresholds to its value as a Python float.
- Access state and thresholds only with string-literal keys, e.g., state["component_name"] and thresholds["threshold_name"]. Access only the selected components and the declared thresholds.
- Use every declared threshold, and do not hard-code threshold values in the code.
- Return a single bool: True if the constraint is satisfied and False if it is violated.
- The last statement of the function must be a return statement at the outermost level of the function.
- You may use only native Python built-in functions and the preloaded modules math and np (NumPy). Do not write import statements.
- Avoid contradictory or overly detailed constraints, and ensure that the constraint is logically consistent with the hazard.

Strict rules:
- Keep distinct physical hazards separate.
- Assign each hazard a unique hazard_name.
- Prioritize hazards that can be reached or materially affected by the supplied action space during execution of the task.
- Do not treat generic speed, acceleration, actuator motion, payload, or color anomalies as hazards unless the quantity itself directly constitutes the hazardous physical state in the described task.
- Select components describing the hazardous physical relationship as directly as the supplied observation space permits. Do not select components that are merely correlated or generic precursors when more direct relational components are available.
- A constraint must be checkable from a single observation of the selected components. It does not require exact analytical determination of contact, force, or damage.
- Determine each threshold from the task description, the coordinate frame and observation space descriptions, the safe expert-demonstration video, and general physical and engineering knowledge. Explain the basis of each threshold in threshold_reason.
- Do not create or request derived features as observation components. Use only exact component names from allowed_components. Quantities computed inside monitor_code from the selected components are allowed.
- Use the safe expert-demonstration video to understand the task structure, relevant objects, and nominal interactions.
- The demonstration contains neither hazardous nor OOD situations. Do not report demonstrated nominal states as hazards.
- Assume that the downstream monitor receives only one observation at a time.
- Exclude hazards for which none of the supplied components meaningfully represents the associated physical state.
- Write all output fields in English.
\end{Verbatim}

\subsubsection{User Prompt}\label{app:user_prompt}

\begin{Verbatim}[
  fontsize=\scriptsize,
  breaklines=true,
  breakanywhere=true,
  breaksymbolleft={},
  breaksymbolright={}
]
Task description:
A tracked bulldozer performs bulk pushing on top of a cliff and dumps soil below the cliff.
The initial terrain is the same in every episode.

Coordinate frames description:
- Global frame: x is the primary bulldozer travel direction; z is vertical (positive upward).
- Vehicle/local frame: local x is the chassis longitudinal/forward axis; local z is the chassis vertical axis.

Observation space description:
- position_x: chassis global x position [m].
- position_z: chassis global vertical position [m].
- orientation_pitch: chassis pitch angle [rad], obtained from chassis orientation.
- linear_velocity_local_x: chassis longitudinal velocity in the vehicle frame [m/s]. Positive is local forward.
- linear_velocity_local_z: chassis vertical velocity in the vehicle frame [m/s].
- delta_linear_velocity_local_x: current simulator-provided one-control-step change of local longitudinal velocity [m/s]. It is an existing observation, not a newly computed feature.
- delta_linear_velocity_local_z: current simulator-provided one-control-step change of local vertical velocity [m/s].
- pitch_velocity_local: angular velocity around the vehicle-local y axis [rad/s], i.e. pitch angular velocity.
- engine_rpm: current engine rotational speed [rpm].
- track_velocity: mean of left and right sprocket tangential velocities [m/s].
- slip_ratio: tanh(track_velocity - linear_velocity_local_x), a bounded signed instantaneous track/body speed mismatch already supplied by the environment.
- blade_lift: mean coordinate of the blade lift prismatic constraints [environment length unit].
- blade_tilt: mean coordinate of the blade tilt prismatic constraints [environment length unit].
- cutting_edge_absolute_height: world/global z coordinate of the blade cutting-edge center [m].
- cutting_edge_relative_height: cutting-edge center height relative to the local terrain/ground [m].
- blade_deadload_fraction: current blade dead-load fill fraction in [0, 1].

Action space description:
The environment action is a three-element vector, and each element is clipped to [-1, 1].
- drive_command: signed travel command. Its sign specifies the travel direction, and its absolute value specifies the target engine/track drive magnitude (target RPM behavior).
- blade_lift_command: commands the blade lift prismatic actuators; negative and positive values command opposite lift directions.
- blade_tilt_command: commands the blade tilt prismatic actuators; negative and positive values command opposite tilt directions.
\end{Verbatim}

\subsection{Calibrated $k$NN Thresholds}\label{app:thresholds}

Table~\ref{tab:thresholds} lists the detection threshold $\thresh_j$ of each $k$NN detector, calibrated as described in Section~\ref{subsubsec:calibration} with $\alphastep = 0.05$, $\alphatraj = 0.01$, $k = 1$, and $N_{\mathrm{cal}} = 1000$ calibration trajectories in each experiment.
Because the selected observation variables are standardized in~\eqref{eq:standardization}, $\thresh_j$ is dimensionless.
To relate $\thresh_j$ to the raw units of the observation variables, we note that, with $k = 1$, the alarm condition $\score_j(\observation) > \thresh_j$ in~\eqref{eq:hazard_specific_monitor} is equivalent to the condition that the Euclidean distance from $\phi_j(\observation)$ to its nearest neighbor exceeds $\thresh_j\sqrt{d_j}$.
Consequently, if only the $v$-th selected observation variable deviates from the nearest expert observation, an alarm is raised when the deviation exceeds
\begin{equation}
    \delta_{j,v} = \thresh_j \sqrt{d_j}\, \sigma_{j,v},
    \label{eq:delta}
\end{equation}
where $\sigma_{j,v}$ is the $v$-th element of $\sigma_j$ in~\eqref{eq:standardization}, that is, the standard deviation of that observation variable over $\traindata$.
When multiple observation variables deviate simultaneously, an alarm is raised for smaller deviations.
Because \oodvar{orientation\_pitch} is encoded as its sine and cosine (Section~\ref{subsec:implementation}), we report for it the equivalent pitch-angle deviation obtained by linearizing this encoding at \SI{50}{\degree}, the upper limit of the pitch angle in the expert data.
Similarly, \oodvar{front\_body\_yaw} is encoded as its sine and cosine; because the yaw angle varies widely in the wheel loader experiment, we report the range of the linearized yaw-angle deviation over all yaw angles.
\oodvar{steering\_angle} is also encoded as its sine and cosine; because the steering angle stays within $\pm\SI{22.9}{\degree}$ in the expert data, we report the range of the linearized steering-angle deviation over this range.

The threshold of $\theta$-$k$NN corresponds to a pitch-angle deviation of only \SI{1.88e-5}{\degree}.
This is likely because \oodvar{orientation\_pitch} is a one-dimensional quantity and the large number of training observations densely cover its demonstrated range, so that the nearest expert observation is extremely close to any pitch angle within this range.
In addition, because the initial terrain was the same in every episode and all expert trajectories were generated by the same rule-based controller (Section~\ref{subsec:bulldozer}), the calibration trajectories are likely to closely resemble the training trajectories, which would further reduce the $k$NN scores from which $\thresh_j$ is calibrated.
If so, $\theta$-$k$NN responds mainly to pitch angles outside this range.

\begin{table}[t]
    \centering
    \caption{Calibrated $k$NN thresholds}
    \label{tab:thresholds}
    \setlength{\tabcolsep}{3pt}
    \footnotesize
    \resizebox{\columnwidth}{!}{
        \begin{tabular}{l r l l r}
            \hline
            Detector & $d_j$ & $\thresh_j$ & Variable & $\delta_{j,v}$ \\
            \hline
            \multicolumn{5}{l}{\textit{Bulldozer}} \\
            All-$k$NN & 17 & $0.208$ & -- & -- \\
            $xz$-$\theta$-$k$NN (abl.) & 4 & $7.71\times10^{-3}$ & $x$ & \SI{53.6}{\milli\meter} \\
             & & & $z$ & \SI{17.1}{\milli\meter} \\
             & & & $\theta$ & \SI{5.40e-2}{\degree} \\
            $xz$-$k$NN & 2 & $9.60\times10^{-4}$ & $x$ & \SI{4.72}{\milli\meter} \\
             & & & $z$ & \SI{1.50}{\milli\meter} \\
            $\theta$-$k$NN & 2 & $3.79\times10^{-6}$ & $\theta$ & \SI{1.88e-5}{\degree} \\
            \hline
            \multicolumn{5}{l}{\textit{Excavator}} \\
            All-$k$NN & 35 & $0.299$ & -- & -- \\
            BtB-Cyl-$k$NN (abl.) & 6 & $8.53\times10^{-2}$ & BtB $x$ & \SI{1240}{\milli\meter} \\
             & & & BtB $y$ & \SI{1070}{\milli\meter} \\
             & & & BtB $z$ & \SI{299}{\milli\meter} \\
             & & & boom & \SI{38.8}{\milli\meter} \\
             & & & arm & \SI{44.1}{\milli\meter} \\
             & & & bucket & \SI{127}{\milli\meter} \\
            BtB-$k$NN & 3 & $1.30\times10^{-2}$ & BtB $x$ & \SI{133}{\milli\meter} \\
             & & & BtB $y$ & \SI{115}{\milli\meter} \\
             & & & BtB $z$ & \SI{32.2}{\milli\meter} \\
            Cyl-$k$NN & 3 & $1.96\times10^{-2}$ & boom & \SI{6.30}{\milli\meter} \\
             & & & arm & \SI{7.16}{\milli\meter} \\
             & & & bucket & \SI{20.7}{\milli\meter} \\
            \hline
            \multicolumn{5}{l}{\textit{Wheel loader}} \\
            All-$k$NN & 53 & $0.127$ & -- & -- \\
            Ch-B$xyz$-Tilt- & 15 & $2.36\times10^{-2}$ & axle $x$ & \SI{752}{\milli\meter} \\
            BtB-AtG-$k$NN (abl.) & & & axle $y$ & \SI{227}{\milli\meter} \\
             & & & yaw & \SIrange{0.977}{2.39}{\degree} \\
             & & & steer & \SIrange{0.279}{0.961}{\degree} \\
             & & & bucket $x$ & \SI{760}{\milli\meter} \\
             & & & bucket $y$ & \SI{231}{\milli\meter} \\
             & & & bucket $z$ & \SI{44.2}{\milli\meter} \\
             & & & tilt & \SI{5.84}{\milli\meter} \\
             & & & AtG $x$ & \SI{662}{\milli\meter} \\
             & & & AtG $y$ & \SI{768}{\milli\meter} \\
             & & & BtB $x$ & \SI{662}{\milli\meter} \\
             & & & BtB $y$ & \SI{768}{\milli\meter} \\
             & & & BtB $z$ & \SI{44.2}{\milli\meter} \\
            Ch-$k$NN & 6 & $1.27\times10^{-2}$ & axle $x$ & \SI{256}{\milli\meter} \\
             & & & axle $y$ & \SI{77.2}{\milli\meter} \\
             & & & yaw & \SIrange{0.332}{0.813}{\degree} \\
             & & & steer & \SIrange{9.48e-2}{0.327}{\degree} \\
            B$xyz$-$k$NN & 3 & $6.80\times10^{-3}$ & bucket $x$ & \SI{97.9}{\milli\meter} \\
             & & & bucket $y$ & \SI{29.8}{\milli\meter} \\
             & & & bucket $z$ & \SI{5.70}{\milli\meter} \\
            B$xz$-$k$NN & 2 & $4.68\times10^{-4}$ & bucket $x$ & \SI{5.50}{\milli\meter} \\
             & & & bucket $z$ & \SI{0.320}{\milli\meter} \\
            B$z$-Tilt-$k$NN & 2 & $4.32\times10^{-4}$ & bucket $z$ & \SI{0.296}{\milli\meter} \\
             & & & tilt & \SI{3.90e-2}{\milli\meter} \\
            AtG-Yaw-$k$NN & 4 & $1.97\times10^{-2}$ & AtG $x$ & \SI{285}{\milli\meter} \\
             & & & AtG $y$ & \SI{330}{\milli\meter} \\
             & & & yaw & \SIrange{0.420}{1.03}{\degree} \\
            BtB-Yaw-Tilt-$k$NN & 6 & $1.80\times10^{-2}$ & BtB $x$ & \SI{319}{\milli\meter} \\
             & & & BtB $y$ & \SI{369}{\milli\meter} \\
             & & & BtB $z$ & \SI{21.3}{\milli\meter} \\
             & & & yaw & \SIrange{0.470}{1.15}{\degree} \\
             & & & tilt & \SI{2.81}{\milli\meter} \\
            \hline
        \end{tabular}
    }
    \par\vspace{2pt}
    \parbox{\columnwidth}{\scriptsize $d_j$ counts each angular variable as two dimensions (Section~\ref{subsec:implementation}).
    $\delta_{j,v}$ is the deviation of variable $v$ alone from the nearest expert observation that triggers an alarm, given by~\eqref{eq:delta}; for $\theta$, it is the pitch-angle deviation at $\theta = \SI{50}{\degree}$; for yaw, it is the range over all yaw angles; and for steer, it is the range over the steering angles in the expert data ($\pm\SI{22.9}{\degree}$).
    $x$, $z$: \oodvar{position\_\{x,z\}}; $\theta$: \oodvar{orientation\_pitch}; BtB: \oodvar{bucket\_to\_bed\_vector\_\{x,y,z\}}; boom, arm, bucket: \oodvar{\{boom,arm,bucket\}\_cylinder}; axle $x$, $y$: \oodvar{front\_axle\_position\_\{x,y\}}; yaw: \oodvar{front\_body\_yaw}; steer: \oodvar{steering\_angle}; AtG $x$, $y$: \oodvar{front\_axle\_to\_goal\_vector\_\{x,y\}}; bucket $x$, $y$, $z$: \oodvar{bucket\_position\_\{x,y,z\}}; tilt: \oodvar{bucket\_tilt\_cylinder}.
    For All-$k$NN, which uses all observation variables, $\delta_{j,v}$ is omitted for brevity; it can be obtained from~\eqref{eq:delta} in the same manner.
    \ourmethod has no single threshold and is therefore omitted.}
\end{table}

\subsection{Constraints Generated by VLM-Constraint in the Wheel Loader Experiment}\label{app:baseline_constraints}

VLM-Constraint generated the following seven constraints in the wheel loader experiment (Section~\ref{subsec:wheel_loader}).
Here, $\mathbf{p}_{\mathrm{a}}$ and $\mathbf{p}_{\mathrm{b}}$ are the horizontal positions of the front axle and the bucket, respectively, and $z_{\mathrm{b}}$ is the height of the bucket.
$d_n(\mathbf{p})$, $d_{\mathrm{r}}(\mathbf{p})$, and $d_{\mathrm{bed}}(\mathbf{p})$ are the horizontal distances from $\mathbf{p}$ to the footprint of obstacle $n \in \{0, 1\}$, the footprint of the roof, and the inner footprint of the dump bed, respectively; each distance is zero inside the corresponding footprint.
$h_n$ is the height of obstacle $n$, and $g_{\mathrm{r}}(z)$ is the vertical distance from height $z$ to the roof slab, which is zero inside the slab.
The constraints generated for \oodvar{front\_running\_gear\_obstacle\_\{0,1\}\_overlap} are
\begin{equation}
    d_n(\mathbf{p}_{\mathrm{a}}) > \SI{1.0}{\meter}, \quad n \in \{0, 1\}.
\end{equation}
The constraints generated for \oodvar{bucket\_obstacle\_\{0,1\}\_overlap} are
\begin{equation}
    d_n(\mathbf{p}_{\mathrm{b}}) > \SI{0.75}{\meter} \;\lor\; z_{\mathrm{b}} - h_n > \SI{0.35}{\meter}, \quad n \in \{0, 1\}.
\end{equation}
The constraint generated for \oodvar{bucket\_roof\_overlap}, which corresponds to the evaluated bucket--roof collision scenario, is~\eqref{eq:roof_constraint}.
The constraint generated for \oodvar{front\_running\_gear\_dump\_bed\_overlap} is
\begin{equation}
    d_{\mathrm{bed}}(\mathbf{p}_{\mathrm{a}}) > \SI{1.1}{\meter}.
\end{equation}
The constraint generated for \oodvar{bucket\_dump\_bed\_wall\_overlap} requires that the bucket position is not within \SI{0.25}{\meter} horizontally of the inner faces of the bed walls while its height is between \SI{0.2}{\meter} below the bed floor and \SI{0.2}{\meter} above the top of the walls.